\documentclass[lettersize,journal]{IEEEtran}
\usepackage{booktabs}
\usepackage{tabularx}
\usepackage{pgfplots}
\usepackage{xurl}
   \pgfplotsset{compat=1.18}
\definecolor{cleerorange}{HTML}{B8663B}  
\definecolor{cleerocean}{HTML}{033845}   
\definecolor{cleercool}{HTML}{819CA2}    
\definecolor{cleermist}{HTML}{E6ECED}    
\definecolor{cleerink}{HTML}{242424}     
\colorlet{cleersub}{cleerink!70!white}
\colorlet{cleergrid}{cleercool!35!white}
\colorlet{cleersoft}{cleercool!60!white}
\colorlet{cleerO1}{cleerorange!35!white}
\colorlet{cleerO2}{cleerorange!57!white}
\colorlet{cleerO3}{cleerorange!78!white}
\colorlet{cleerO4}{cleerorange}
\colorlet{cleerB1}{cleerocean!35!white}
\colorlet{cleerB2}{cleerocean!51!white}
\colorlet{cleerB3}{cleerocean!67!white}
\colorlet{cleerB4}{cleerocean!84!white}
\colorlet{cleerB5}{cleerocean}
\pgfplotsset{
  cleer/.style={
    axis lines=left, axis line style={draw=none}, tick style={draw=none},
    grid style={cleergrid, line width=0.4pt},
    tick label style={font=\scriptsize, text=cleersub},
    label style={font=\footnotesize, text=cleerink},
    legend style={draw=none, fill=none, font=\scriptsize, text=cleerink},
    legend cell align=left,
  },
}
\usepackage{pifont}
\usepackage{amsmath}

\usepackage{colortbl}
\usepackage{xcolor}
\definecolor{okgreen}{HTML}{2E7D32}
\providecolor{cleerink}{HTML}{242424}
\providecolor{cleermist}{HTML}{E6ECED}
\definecolor{nored}{HTML}{C62828}
\newcommand{\cmYes}{\textcolor{okgreen}{\ding{51}}}
\newcommand{\cmPart}{\textcolor{cleerink!55!white}{$\boldsymbol{\sim}$}}
\newcommand{\cmNo}{\textcolor{nored}{\ding{55}}}
\newcolumntype{Y}{>{\raggedright\arraybackslash}X}
\newcolumntype{Z}{>{\columncolor{cleermist}\raggedright\arraybackslash}X}
\newcommand{\ent}[2]{\hangindent=1.15em\hangafter=1\makebox[1.15em][l]{#1}#2}
\usepackage{amsmath,amsfonts}
\usepackage{algorithmic}
\usepackage{algorithm}
\usepackage{array}
\usepackage[caption=false,font=normalsize,labelfont=sf,textfont=sf]{subfig}
\usepackage{textcomp}
\usepackage{stfloats}
\usepackage{url}
\usepackage{verbatim}
\usepackage{graphicx}
\usepackage{cite}
\usepackage{hyperref}
 \usepackage{booktabs}

\newcommand{\part}{$\sim$}

\begin{document}

\title{CLEER-Text: An Empirical Framework for Estimating Closed-Model Inference Energy from Pruned Proxies}

\author{Nidhal Jegham, Chan Young Koh, Boris Gamazaychikov, Sasha Luccioni
\IEEEmembership{Sustainable AI Group}}

\markboth{IEEE Transactions on Sustainable Computing}%
{Shell \MakeLowercase{\textit{et al.}}: A Sample Article Using IEEEtran.cls for IEEE Journals}

\maketitle

\begin{abstract}As the usage of artificial intelligence (AI) models grows, it becomes crucial to quantify and track their ensuing environmental impacts. The CLEER (Closed-model Latent Energy Estimation Range) methodology aims to estimate the energy consumption of closed AI models, expressed as a mean and standard deviation, for both prefill and output tokens. It is based on the following four-stage process:
1) Testing active-parameter pruned open-weight models to gather ground truth regarding power draw and latency; 
2) Mapping closed- and open-weight models to find the closest proxy architectures;
3) Projecting based on benchmarked power, throughput, and performance characteristics; and
4) Distributing the weighted proxies to estimate the range of energy per input and output unit.
The goal of this approach is to more accurately estimate the energy demands of the most widely used AI models, enabling users and developers to make more informed decisions in their personal and professional AI use.
\end{abstract}

\section{Introduction}

As AI models mature from scientific prototypes into the core components of systems used by millions of people, it becomes increasingly important to measure and track their energy demands and environmental impacts. However, accurately measuring these is predicated upon having access to both the hardware models are running on and information on where that hardware is located and how it is powered. While this kind of measurement can be straightforward for open-weight models,

which can be self-hosted, it is impossible for closed models.
Because these models are accessible only via user interfaces or Application Programming Interfaces (APIs), they remain `black boxes' when it comes to their energy usage, leaving users in the dark with regard to the environmental consequences of their AI use.

To help bridge the gap between open-weight and closed AI model energy, we propose CLEER (Closed-model Latent Energy Estimation Range), an empirically informed approach that attributes the power draw of closed models not as a fixed, inherent property, but as a dynamic result of their deployment configuration – based on factors like model latency, batch size, and hardware type. This approach leverages the most extensive empirical testing of the energy consumption of different open-weight models to date to estimate the energy of closed models.

In the current paper, we describe the CLEER approach and how it can be used by developers, enterprises, and individuals to estimate the environmental impacts of their use of AI systems. We start, in Section~\ref{HowDo}, by exploring how AI systems are deployed at scale; we follow, in Section~\ref{related}, with a description of the existing approaches to estimate the energy use and carbon emissions of AI models. In the following sections, we introduce the four stages of the CLEER approach:  testing (Section~\ref{testing-methodology}), mapping (Section~\ref{sec_clustering-architectures}), projection (Section~ \ref{sec_projecting}) and distribution alongside end-to-end validation (Section~\ref{sec_distributing}). Section~\ref{sec_benchmark} discusses the results and proposes a new methodology to evaluate models. We conclude, in Section~\ref{sec_conclusion}, with a discussion of how this approach can be used in practice to estimate and report the environmental impacts of AI.

\section{Deploying AI at Scale} \label{HowDo}

The energy consumption profile of an AI model is a product of three factors: 
\begin{itemize}
    \item \emph{Model size and architecture}: number of parameters, structural sparsity, number of layers, etc.;
    \item \emph{Hardware infrastructure}: the number and type of accelerators and parallelization techniques that are used to deploy it;
    \item \emph{Serving conditions}: concurrency, quantization, disaggregated inference, etc.

\end{itemize}

Together, these define its compute intensity and overall energy use -- understanding all three is therefore essential to reflect realistic deployment conditions.
\subsection{Architecture and Size}\label{2.1.-active-vs.-total-parameters}
 Although early frontier AI models relied predominantly on dense architectures, modern systems have largely transitioned to Mixture-of-Experts (MoE). While dense models activate their entire parameter set for every forward pass~\cite{grattafiori2024llama}, MoE architectures utilize a collection of modular sub-networks, known as experts, activating only a subset $k$ of experts for any given token. This architecture was popularized at scale by models such as Mixtral 8x7B~\cite{jiang2024mixtral} and has since become the dominant design across modern model families, including DeepSeek~\cite{deepseekai2025deepseekv3technicalreport}, Qwen~\cite{yang2025qwen3technicalreport}, and Gemma~\cite{gemmateam2026gemma4technicalreport}. By routing tokens conditionally, MoE allows developers to scale capacity and knowledge retention by orders of magnitude without incurring a proportional increase in computational cost, ensuring high throughput and low latency.

Because MoE models activate only a subset of parameters for each token, each model is characterized by both its \emph{total} and its \emph{active} parameter counts alongside the number of its \textit{total and active experts}. In each layer of an MoE network, a router assigns each input token to only a few $k$ selected experts, while the rest do not get activated. Consequently, an MoE model’s total parameters govern the static memory needed to load the model, whereas its active parameters dictate the computational workload per generated token. While the total parameter count of MoE models has been growing rapidly in recent years, their active parameter count has grown at a much slower pace. As shown in Figure~\ref{fig:1}, although total parameters across open-weight models range from 20 billion to 2.8 trillion, active parameters stay confined to a much narrower band between 3 and 104 billion. For instance, even the 2.8-trillion-parameter Kimi K3 (896 routed and 2 shared experts)~\cite{kimiteam2026kimik3openfrontier} activates only roughly 104 billion parameters per token (16 routed and 2 shared experts), doing the effective computational work of an equivalent 100-billion-parameter dense model. Because active parameters determine the actual computational load executed on the hardware per token, they also drive runtime compute and power draw far more directly than total model size. Nevertheless, this comparatively modest growth in active parameters still translates into higher energy consumption, as larger architectures require more energy than smaller models of a similar release date~\cite{luccioni2024power}.

\providecolor{cleerorange}{HTML}{B8663B} 
\providecolor{cleerocean}{HTML}{033845}
\providecolor{cleerink}{HTML}{242424}
\colorlet{cleersub}{cleerink!70!white}
\colorlet{cleergrid}{cleerocean!12!white}

\begin{figure*}
    \centering
    \begin{tikzpicture}[lbl/.style={font=\scriptsize, text=cleerink, fill=white, draw=cleergrid, rounded corners=1.5pt, inner sep=2pt}]
    \begin{axis}[
        width=0.9\linewidth, height=7cm,
        xmin=-1, xmax=44, ymin=0, ymax=3200,
        axis lines=left, axis line style={draw=none},
        xtick=\empty, ytick={0,500,1000,1500,2000,2500,3000},
        ymajorgrids, grid style={cleergrid, line width=0.4pt},
        tick style={draw=none}, tick label style={font=\footnotesize, text=cleersub},
        scaled y ticks=false, yticklabel style={/pgf/number format/1000 sep={{{,}}}},
        xlabel={Models, sorted by total parameters}, ylabel={Parameters (B)},
        label style={font=\small, text=cleerink},
        legend style={at={(0.02,0.97)}, anchor=north west, draw=none, fill=none, font=\small, text=cleerink},
        legend cell align=left,
    ]
    \addplot[draw=none, fill=cleerocean, fill opacity=0.06, forget plot] coordinates {(0,20) (1,26) (2,30) (3,30) (4,30) (5,30.5) (6,30.5) (7,30.5) (8,30.5) (9,35) (10,35) (11,80) (12,80) (13,109) (14,119) (15,120) (16,122) (17,235) (18,235) (19,235) (20,284) (21,309) (22,320) (23,357) (24,357) (25,397) (26,400) (27,428) (28,480) (29,671) (30,671) (31,671) (32,675) (33,744) (34,744) (35,750) (36,1000) (37,1000) (38,1000) (39,1000) (40,1020) (41,1600) (42,2400) (43,2800)} \closedcycle;
    \addplot[cleerocean, line width=1.4pt, mark=*, mark size=1.6pt, mark options={draw=white, line width=0.4pt}]
        coordinates {(0,20) (1,26) (2,30) (3,30) (4,30) (5,30.5) (6,30.5) (7,30.5) (8,30.5) (9,35) (10,35) (11,80) (12,80) (13,109) (14,119) (15,120) (16,122) (17,235) (18,235) (19,235) (20,284) (21,309) (22,320) (23,357) (24,357) (25,397) (26,400) (27,428) (28,480) (29,671) (30,671) (31,671) (32,675) (33,744) (34,744) (35,750) (36,1000) (37,1000) (38,1000) (39,1000) (40,1020) (41,1600) (42,2400) (43,2800)};
    \addlegendentry{Total parameters}
    \addplot[cleerorange, line width=1.4pt, mark=*, mark size=1.6pt, mark options={draw=white, line width=0.4pt}]
        coordinates {(0,3.6) (1,4) (2,3) (3,3) (4,3) (5,3.3) (6,3.3) (7,3.3) (8,3.3) (9,3) (10,3) (11,3) (12,3) (13,17) (14,6.5) (15,5.1) (16,10) (17,22) (18,22) (19,22) (20,13) (21,15) (22,18) (23,32) (24,32) (25,17) (26,17) (27,22) (28,35) (29,37) (30,37) (31,37) (32,41) (33,40) (34,40) (35,40) (36,32) (37,32) (38,32) (39,32) (40,42) (41,49) (42,95) (43,104)};
    \addlegendentry{Active parameters}
    \begin{scope}[
        every pin/.style={font=\scriptsize, text=cleerink, fill=white, inner sep=1pt},
        every pin edge/.style={draw=cleersub, line width=0.4pt, shorten <=2.5pt},
    ]
    \node[coordinate, pin={[pin distance=0.7cm]180:Kimi K3}]          at (axis cs:43,2800) {};
    \node[coordinate, pin={[pin distance=0.7cm]180:Qwen3.8 2.4T}]     at (axis cs:42,2400) {};
    \node[coordinate, pin={[pin distance=0.7cm]180:DeepSeek V4 Pro}]  at (axis cs:41,1600) {};
    \node[coordinate, pin={[pin distance=0.7cm]270:Kimi K2 family}]   at (axis cs:37.5,1000) {};
    \node[coordinate, pin={[pin distance=0.6cm]135:GLM-5.2}]          at (axis cs:35,750) {};
    \end{scope}
    \end{axis}
    \end{tikzpicture}
    \caption{Active versus total parameters for the top open-weight models according to Artificial Analysis~\cite{artificialanalysis}, a platform providing a comparison of AI models.}
    \label{fig:1}
\end{figure*}
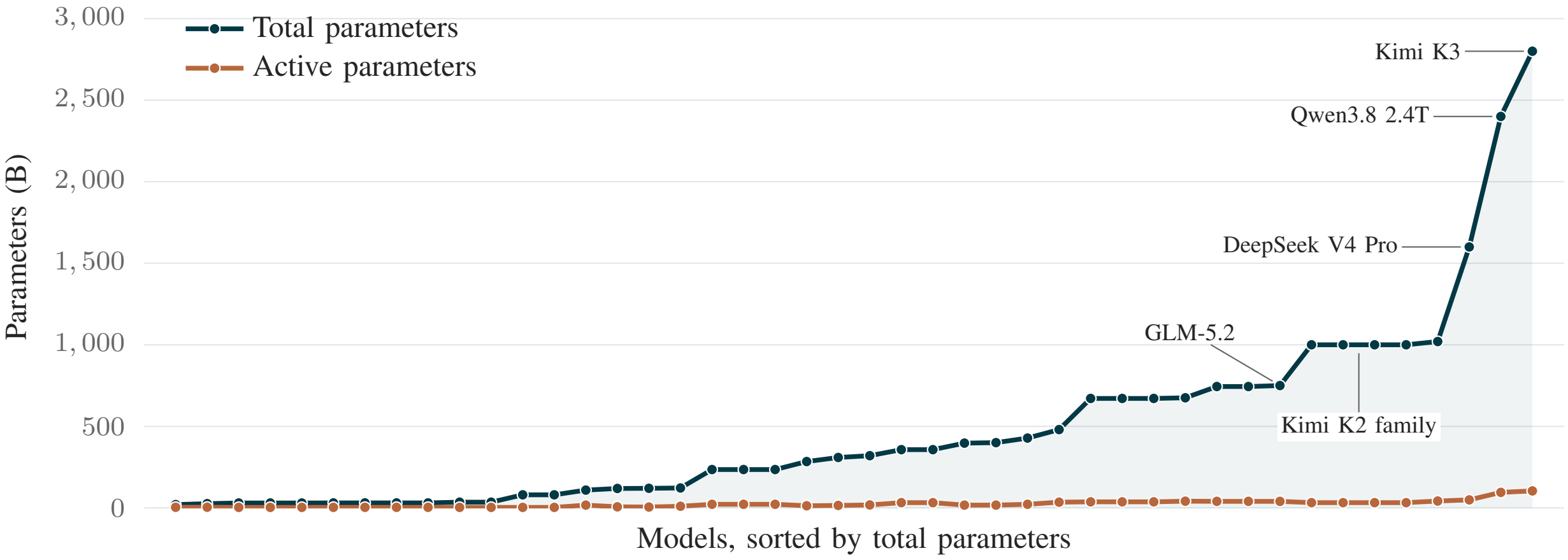

\subsection{Hardware Infrastructure}\label{subsec_hardware_topology}

Serving thousands of concurrent users on models with trillions of parameters far exceeds the memory capacity of any individual accelerator. To support these workloads, AI companies rely on enterprise-grade hardware clusters composed of AI accelerators such as NVIDIA Graphics Processing Units (GPUs)~\cite{googlecloud_gpu_ai} or Google's Tensor Processing Units (TPUs)~\cite{googlecloud_tpu} to deploy AI models. However, even for models below the trillion-parameter mark, a standard 8-GPU node is insufficient to store model weights alongside the prohibitive key-value (KV) cache footprints generated by thousands of active sessions without exhausting the memory and pushing latency well above tolerable thresholds.

To sustain low latency and high concurrency, AI model providers therefore distribute inference across hundreds of accelerators using techniques such as expert parallelism (EP)~\cite{lepikhin2021gshard}, which places experts on different accelerators, rather than splitting each layer's weight matrices across devices (tensor parallelism (TP)~\cite{shoeybi2019megatron}) or assigning consecutive layers to different devices (pipeline parallelism (PP)~\cite{huang2019gpipe}). By deploying a subset of experts on each accelerator, when a token is routed to a particular expert, its computational load is sent to the accelerator hosting that expert. For instance, DeepSeek serves its 671B-parameter V3 model with 144-way expert parallelism (EP144) during decoding, with each GPU holding two routed experts and one shared expert. The resulting 288 routed slots cover all 256 experts, plus 32 redundant copies of the most heavily utilized experts to balance load. Since each token activates only $k=8$ routed experts, a token touches only a small subset of the GPUs rather than the full deployment~\cite{zuo2025servinglargelanguagemodels}. From an energy measurement perspective, a reliable estimation framework can only reach truly representative serving conditions by replicating or simulating this deployment scale, instead of benchmarking on a single GPU node.

\subsection{Software Serving Conditions}\label{parallelization-and-batching}

The energy profile of an inference request is split across two phases: \emph{prefill} and \emph{decode}. During the prefill stage, the model processes the full prompt (including the query and the context) in parallel to generate the initial key-value cache and the first token. Because this phase consists of dense matrix multiplications over the entire sequence length, it is strictly \emph{compute-bound}~\cite{delavande2026}, which means that accelerators operate at or near their maximum power draw and thermal design limits~\footnote{This is often referred to as TDP, or Thermal Design Power, which varies from approximately 50W for standard mid-range CPUs to over 1000W for high-end cloud GPUs.}. Conversely, the autoregressive decode phase generates output sequentially, i.e. token by token. Because each forward pass must stream all active weights and cache states from high-bandwidth memory (HBM) to compute a single token, decoding is inherently \emph{memory-bandwidth-bound} -- this means that under single-query regimes, this phase leaves accelerators heavily underutilized, frequently operating at only 30\% to 60\% of peak power capacity~\cite{jegham2025hungryaibenchmarkingenergy}.

To overcome this memory bottleneck, modern serving stacks increasingly rely on disaggregated prefill and decode pipelines: rather than running both phases on the same cluster, each phase is assigned a dedicated cluster optimized for that stage. For instance, DeepSeek reports deploying a 32-GPU cluster for prefilling and a 144-GPU cluster for decoding~\cite{zuo2025servinglargelanguagemodels}. To further relieve memory-bandwidth constraints and reduce memory footprint, model providers also rely on quantization, which lowers the numerical precision used to store and compute model weights and activations. While earlier serving setups relied on 16-bit (FP16) and 8-bit (FP8) precision, modern frontier models increasingly adopt FP4~\cite{deepseekai2026deepseekv4}. Moving from FP8 to FP4 halves the bits per value and, consequently, the volume of data that must be streamed from memory at each decode step, reducing both latency and energy cost.

Additionally, to sustain high accelerator utilization, hyperscalers serve models with continuous batching~\cite{yu2022orca, deepseekai2026deepseekv4}. Unlike static batching, where a fixed batch of requests must fully complete before new ones are admitted -- leaving accelerators idle as shorter queries terminate early -- continuous batching schedules requests at the token level, admitting new sequences into every forward pass as soon as capacity frees up. This keeps the cluster persistently occupied and amortizes memory-access overhead across many concurrent sequences. Because each forward pass is shared among all active users, the energy attributable to an individual request varies dynamically with real-time traffic volume and deployment conditions. However, AI companies rarely operate production hardware at low batch sizes (i.e., 1 to 8 requests per batch)~\cite{zuo2025servinglargelanguagemodels}, and instead scale compute instances with demand to maintain high, sustained batch sizes across active clusters.

\section{Previous Work in AI Energy Estimation} \label{related}

Multiple existing approaches have attempted to estimate the energy cost of closed models from observable characteristics - for instance, Epoch AI~\cite{chatgptenergyepoch} estimates GPT-4o's energy per query from first principles, combining assumed parameter counts, GPU utilization, and power draw on H100s to arrive at roughly 0.3~Wh. However, every input is assumed rather than measured, and deployment conditions are collapsed into a single utilization factor—yielding a wide range of 0.1 to 4~Wh that cannot be used to inform user decisions. Another example is the Greenpixie methodology~\cite{greenpixie} which benchmarks open-weight models on two different sets of hardware, using Bayesian regression to estimate the energy cost of closed models. However, since model size is assigned based on naming conventions,
successive generations within a tier are indistinguishable from each other in terms of energy cost, disregarding the efficiency improvements that each new generation brings. Furthermore, their testing is not reflective of the data center serving conditions that we described in Sec.~\ref{HowDo}, which can yield energy profiles that do not reflect realistic deployment conditions and optimizations.

Programmatic approaches to energy estimation also exist—for instance, the EcoLogits package~\cite{rince2025ecologits} fits GPU energy per output token as a function of active-parameter count and batch size based on the ML.ENERGY leaderboard, which estimates closed model sizes based on token pricing or third-party estimates~\cite{mlenergy}. They then apply these estimates to closed models to estimate their energy footprint. However, this entails several limitations: for one, the initial model size estimates are imperfect since pricing is often more indicative of market pressure or commercial strategies than of true underlying parameter counts (and third-party estimates are unreliable given the secrecy that surrounds models' size and parameter counts). Furthermore, since the regression approach that is used is fitted on models below 200 billion parameters, applying it to frontier models, which usually exceed this threshold in size, requires extrapolation that affects prediction accuracy. 

Our current approach builds upon our previous work, which used tokens per second (TPS) and time to first token (TTFT) quantiles to estimate model latency, multiplying that latency by a power draw estimate based on the total number of parameters to estimate total energy use~\cite{jegham2025hungryaibenchmarkingenergy}. However, although this approach grounded the estimate in observable latency, it overly simplified realistic deployment conditions by assigning the same power draw range to any two models of roughly the same size, ignoring their deployment configurations (e.g., type and number of accelerators, quantization, and batching), which can alter the energy profile of a model significantly~\cite{delavande2026}. 

\begin{table*}[t]
\centering
\caption{Comparison of closed-model inference energy estimation methods across the estimation steps.}
\label{tab:method-comparison}
\small
\renewcommand{\arraystretch}{1.35}
\renewcommand{\tabularxcolumn}[1]{m{#1}}
\setlength{\tabcolsep}{6pt}
\setlength{\aboverulesep}{0pt}
\setlength{\belowrulesep}{0pt}
\begin{tabularx}{\textwidth}{@{}>{\raggedright\arraybackslash}m{3.6cm} Y Y Y Z@{}}
\toprule
\rule[-1.2ex]{0pt}{3.6ex}\textbf{Method component} &
\textbf{EcoLogits}~\cite{rince2025ecologits} &
\textbf{Greenpixie}~\cite{greenpixie} &
\textbf{How Hungry is AI}~\cite{jegham2025hungryaibenchmarkingenergy} &
\textbf{CLEER} \\
\midrule
\rule{0pt}{3ex}Energy data source &
\ent{\cmPart}{Third-party (ML.ENERGY)} &
\ent{\cmYes}{Own measurements} &
\ent{\cmPart}{Third-party ranges, empirically validated} &
\ent{\cmYes}{Own measurements} \\
Production-scale serving &
\ent{\cmNo}{Single node} &
\ent{\cmNo}{Single node} &
\ent{\cmNo}{Single node} &
\ent{\cmYes}{Large-scale deployment simulation} \\
Model size estimation &
\ent{\cmPart}{Leaks and pricing} &
\ent{\cmNo}{Naming conventions} &
\ent{\cmNo}{Naming conventions} &
\ent{\cmYes}{Benchmark-anchored $k$NN} \\
Hardware &
\ent{\cmNo}{Fixed (H100)} &
\ent{\cmPart}{Sampled} &
\ent{\cmPart}{Sampled} &
\ent{\cmYes}{Matched per model} \\
Concurrency &
\ent{\cmNo}{Fixed (batch 64)} &
\ent{\cmPart}{Sampled} &
\ent{\cmNo}{Fixed (batch 8)} &
\ent{\cmYes}{Estimated from speed and size} \\
Speed &
\ent{\cmPart}{Observed, not used for GPU energy} &
\ent{\cmNo}{Not used} &
\ent{\cmYes}{Observed} &
\ent{\cmYes}{Observed} \\
Generation sensitivity &
\ent{\cmPart}{Manual updates only} &
\ent{\cmNo}{Same per tier} &
\ent{\cmPart}{Through speed only} &
\ent{\cmYes}{Per model} \\
End-to-end validation\rule[-1.4ex]{0pt}{0pt} &
\ent{\cmNo}{Not reported} &
\ent{\cmNo}{Not reported} &
\ent{\cmPart}{Against public disclosures} &
\ent{\cmYes}{Held-out open models} \\
\bottomrule
\end{tabularx}

\vspace{4pt}
{\footnotesize \cmYes~Addressed \qquad \cmPart~Partially addressed \qquad \cmNo~Not addressed}
\end{table*}

Table~\ref{tab:method-comparison} compares the CLEER approach against existing methodologies across each estimation stage, showing that it is based on empirical measurements of both model power and latency, tested under conditions that reflect realistic production-scale serving and mathematically grounded model size estimation approaches, which make it the most representative AI energy estimation approach developed to date. 

In order to be representative of real-world deployment settings, the CLEER methodology relies on extensive testing of open-weight models under controlled conditions. To do so, we have developed the following methodology:

\begin{enumerate}

\item \textbf{Testing} active-parameter pruned open-weight models under controlled conditions across different serving configurations, measuring power draw and latency; 
\item \textbf{Mapping} closed- and open-weight models to find the closest proxy architectures, based on a 2-step, K-nearest neighbors clustering approach; 
\item \textbf{Projecting} from the proxy architecture's benchmarked power and throughput curves, using the closed model's own publicly observable performance characteristics; 
\item \textbf{Distributing} the weighted proxies to estimate the \emph{mean} and \emph{standard deviation} of energy consumption per input and output unit for each closed model.
\end{enumerate}

Our empirical evaluation covers 16 pruned open-weight MoE models, ranging from 20B (GPT-OSS-20B) to 2.8T parameters (Kimi K3), benchmarked across three state-of-the-art enterprise-grade GPUs: NVIDIA B300, B200, and H200, making it the most extensive empirical energy measurement testing carried out to date. The output of this process is the \emph{mean} and \emph{standard deviation} of energy consumption per input (cached and uncached) and output unit.
In the following sections, we present each step of our methodology in detail and explain their contribution, starting with model testing.

\section{Testing: Empirical Measurement
Methodology}\label{testing-methodology}

As presented in Section~\ref{HowDo}, serving conditions (both hardware and software) govern the amount of energy a model uses per token as much as the model size, and no single expert parallelism level reflects deployment conditions across all model providers. Infrastructure strategies vary widely based on model architecture, latency targets, hardware availability, and traffic density, and are not reported by any of the AI model developers. Consequently, rather than assuming a single baseline deployment condition, the CLEER framework systematically measures pruned models' performance and energy profiles across a broad matrix of serving configurations, which we describe below.

\subsection{Experimental Protocol Design}\label{framework-design}

As we described in Section~\ref{related}, our empirical evaluation covers 16 pruned open-weight MoE models, ranging from 20B (GPT-OSS-20B) to 2.8T parameters (Kimi K3), benchmarked across three state-of-the-art enterprise-grade GPUs: NVIDIA B300, B200, and H200. In total, the data that we gathered covers over 2,400 runs and more than 425 million tokens processed and generated, which is, to our knowledge, the largest empirical inference energy dataset gathered to date.

We evaluate each model across four axes:

\begin{itemize}
    \item \textbf{Expert Parallelism (EP1--EP8)}: Controls how many experts reside on each accelerator, shaping both throughput and power draw. All models were tested under EP1 and EP2, with additional configurations matched to each model's number of active experts: models with 8 active experts were also tested under EP4 and EP8, models with 4 under EP4, models with 10 under EP5, and models with 6 under EP3 and EP6.
    \item \textbf{Batch Size}: Captures how concurrency affects power draw and throughput. All models were tested at 32, 64, 128, 256, 384, and 512 concurrent requests.
    \item \textbf{Hardware and Precision}: Models were run in 8-bit precision on Hopper GPUs (H200) and 4-bit precision on Blackwell GPUs (B200, B300), reflecting each accelerator's native precision. Models available in both 8-bit and 4-bit precision were tested on both Hopper and Blackwell GPUs.
    \item \textbf{Input and Output Length}: Captures how input length shifts throughput and power draw. All models were tested with input lengths of 100, 500, and 1{,}000 tokens, at a fixed output length of 256 tokens.
\end{itemize}

 For the evaluation dataset, we sample prompts from the MMLU Pro dataset~\cite{wang2024mmlu}, which is commonly used for benchmarking AI model performance. Every configuration—defined by model, EP, quantization format, GPU type and number, prompt length, and batch size—is evaluated across three runs to average out fluctuations. To prevent systematic errors caused by thermal buildup or empirical biases, the execution is fully randomized across configurations with a three-second cool-down after every run. The list of models and their descriptions and the inference stack are in Appendix A. For every configuration, we logged the serving metrics from the run, including prompt and completion token counts, decode throughput (tokens per second) per request and aggregate, TTFT, and latency percentiles separating between prefilling and decoding. Hardware power draw metrics were recorded directly via the \textit{pynvml} package, sampling every 100 ms throughout each run. Each sample recorded power draw in watts per GPU, memory utilization per GPU, clock speeds, memory use, and temperature alongside CPU and memory power draw for B300 node tests.

\subsection{Pruning MoE Models for Representative
Inference}\label{sec3_pruning}

The primary barrier to empirically testing AI inference and measuring its energy demands under realistic deployment conditions is the physical scale of deployment clusters—for instance, deploying DeepSeek V3 across 144 GPUs would cost roughly \$500 per hour (or \$12,000 per day)~\footnote{Pricing estimated based on recent cloud compute pricing for commercial GPU renting on the RunPod platform~\cite{runpod} in October 2026.}. Beyond cost, clusters of this size are rarely available on demand: multi-node capacity is typically secured through reservations or contracts placed months in advance, and even modest configurations of 8 nodes (i.e., 64 GPUs) have become difficult to procure on short notice~\cite{semianalysis2026}. Together, these constraints render large-scale benchmarking prohibitively costly and inaccessible for most researchers, limiting the information available to the community at large. To overcome this, we introduce a form of pruning to simulate the deployment conditions of AI providers.

\subsubsection{Active-Parameter Pruning Methodology}\label{moe-pruning} 

As noted earlier, each token in an MoE architecture activates only $k$ routed experts out of a much larger pool of $N$. Since per-token compute intensity is governed by this active set, retaining only the $k$ experts per layer preserves the arithmetic workload of each token while removing the need to distribute hundreds of experts across many GPUs.

This equivalence maps directly to hardware deployment. In production, DeepSeek serves V3 across 144 GPUs, each hosting two routed experts and one shared expert~\cite{zuo2025servinglargelanguagemodels}. With eight routed experts activated per token, each forward pass consumes the compute equivalent of only four GPUs ($8\text{ active experts} \div 2\text{ experts per GPU}$). Instead of deploying the full 671B-parameter model across 144 accelerators, we can thus reproduce the same per-accelerator compute intensity by deploying the pruned V3 model (37B active parameters) on a single 4-GPU node, with two routed experts and one shared expert per GPU.

Admittedly, routing tokens across 144 GPUs introduces all-to-all communication latency that a single 4-GPU node avoids, so the pruned proxy's throughput represents an upper bound on efficiency. In practice, however, providers reduce much of this latency by overlapping all-to-all communication with computation through pipelining~\cite{deepseekai2025deepseekv3technicalreport}, substantially narrowing the gap between a compact node and a large distributed cluster.

 In  our pruning approach, for each MoE layer, we isolate the designated routed experts $k$ and copy their parameter tensors, along with any associated quantization scale and bias factors. To preserve alignment in the gating mechanism, we slice the router’s projection matrix to retain exclusively the rows corresponding to the remaining $k$ indices. All non-MoE components, including token embeddings, attention blocks, layer normalizations, dense projections, and dedicated shared experts, are preserved. We apply the same mechanism to all modules outside the main transformer layers, such as multi-token prediction (MTP) heads with their own routed experts.

The number of retained experts matches each model's default configuration: DeepSeek V3, Qwen3-235B, GLM-4.7, and GLM-5.2 retain $k=8$~\cite{deepseekai2025deepseekv3technicalreport, qwen3technicalreport, 5team2025glm45agenticreasoningcoding, glm5team2026glm5vibecodingagentic}; Qwen3.5 retains $k=10$~\cite{qwen35}; and Kimi K3 retains $k=16$ of its 896 experts~\cite{kimiteam2026kimik3openfrontier}. Shared experts are excluded from this count and remain permanently active.

During benchmarking, we can vary how these retained experts are mapped to physical hardware to simulate different production setups. For instance, GLM-4.7 ($k=8$) can be tested anywhere from all eight experts on a single GPU to one expert per GPU across eight GPUs. This flexibility allows us to simulate the range of deployment conditions used by model providers, from denser allocations (up to eight experts per GPU for smaller models) to highly distributed systems (one expert per GPU for large frontier models). Dropping the unrouted experts substantially reduces the disk footprint and VRAM required to load each model. Crucially, because the pruned proxy preserves the same attention layers, model depth, numerical precision, and per-token computational workload as the original, the hardware executes an identical arithmetic load for every generated token, allowing a small node to reliably reproduce the latency, throughput, and power draw of a large production cluster.

\subsubsection{Pruning Approach Validation: DeepSeek and GPT-OSS}\label{pruning-validation}

To validate that active parameter pruning reliably proxies full-scale deployments, we evaluate the approach across two case studies: DeepSeek V3, using publicly documented production serving telemetry, and GPT-OSS-20B, where we directly benchmark the full, unpruned checkpoint against its pruned counterpart, on identical hardware.

\paragraph{DeepSeek V3 Case Study}

To ground our proxy in empirical AI deployment operations, we calibrate against the production serving data reported by DeepSeek for their V3 model~\cite{zuo2025servinglargelanguagemodels}. DeepSeek serves this model across a cluster with 144 H800 GPUs for decoding and reports an average decode throughput of 20 tokens per second (TPS) per user request and an aggregate throughput of 1,850 TPS per GPU, corresponding to an average concurrent batch size of approximately 370 across a 4-GPU equivalent slice ($1{,}850 \times 4 \div 20$). However, replicating this regime with the full 671B model on an 8-GPU cluster is impossible due to memory constraints that limit concurrency and throughput.

We therefore simulate these serving conditions by deploying our pruned DeepSeek V3 proxy (which retains eight routed experts and one shared expert) across four NVIDIA H100 GPUs~\footnote{The H800 is the export-compliant alternative to the H100, with limited interconnect bandwidth that only affects large-scale training, not inference~\cite{erdil2024exportcontrols}.}, maintaining the production ratio of two routed experts and one shared expert per accelerator. Since hardware power draw and memory throughput depend on the number of parameters, tensor dimensions, and batch concurrency instead of token semantics, the arithmetic workload and memory cycles per forward pass remain identical to the original model.

The results illustrate that as batch size scales, total system throughput increases from 1,110 TPS to 8,293 TPS, while per-request decode speed drops from 34.7 TPS to 16.1 TPS. At a batch size of 367, the proxy matches DeepSeek's reported target of 20 TPS per request, reaching 7,286 system TPS (1,822 TPS per GPU). This corresponds to a batch size deviation of under 1\% and a per-accelerator throughput deviation of under 2\%, confirming that the pruned 4-GPU proxy closely reproduces the DeepSeek serving conditions.


\paragraph{GPT-OSS-20B Case Study}

To directly benchmark our pruned proxy against an unpruned version of the same model, we deployed the GPT-OSS-20B model~\cite{agarwal2025gpt} in two configurations: the full model (32 experts, with four active) distributed across eight A40 GPUs, and its pruned counterpart (four experts) on a single A40 GPU. Both configurations host four experts per GPU, but they differ in how those experts are used. In the pruned model, all four retained experts are active on every token, so the single GPU always carries a fixed, fully balanced expert workload. In the unpruned model, each token activates four of 32 experts spread across eight GPUs, so the load on any given GPU depends on the router. If routing were skewed, each GPU would effectively operate at a different batch size, and no single pruned batch size would correspond to the full model’s operating point. We therefore route tokens uniformly across all 32 experts. With batch size scaled by 8×, each GPU in the full model then processes the same expert workload as the pruned GPU, making each one a direct counterpart of the pruned configuration. This lets us compare per-GPU throughput at a single matched operating point, isolating the effect of pruning from that of routing imbalance.

Therefore, the full model's batch size is scaled by a factor of eight (i.e., matching a pruned batch size of 32 to a full-model batch of 256). Across five matched batch pairs, with batch sizes ranging from 32 to 384 on the single GPU and 256 to 3,072 on the 8-GPU node, per-GPU throughput scaled from 2,200 to 6,700 tokens per second across both configurations, as shown in Figure~\ref{fig:5}. Per-accelerator throughput was matched for both models within a 7\% maximum deviation. We posit that the marginal throughput increase observed in the pruned setup stems from the absence of inter-GPU all-to-all communication overhead, a discrepancy that in production environments is largely mitigated through overlapping communication and compute kernels.

\providecolor{cleerorange}{HTML}{B8663B}
\providecolor{cleerocean}{HTML}{033845}
\providecolor{cleerink}{HTML}{242424}
\colorlet{cleersub}{cleerink!70!white}
\colorlet{cleergrid}{cleerocean!12!white}

\begin{figure}
    \centering
    \begin{tikzpicture}[pct/.style={font=\scriptsize, text=cleersub, above=2pt}]
    \begin{axis}[
        scale only axis, width=0.76\linewidth, height=4.4cm,
        ybar, bar width=8.5pt, xmin=-0.6, xmax=4.6,
        ymin=0, ymax=7600,
        xtick={0,1,2,3,4},
        xticklabels={{32\\(256)},{64\\(512)},{128\\(1,024)},{256\\(2,048)},{384\\(3,072)}},
        xticklabel style={align=center},
        ytick={0,2000,4000,6000},
        axis lines=left, axis line style={draw=none}, tick style={draw=none},
        ymajorgrids, grid style={cleergrid, line width=0.4pt},
        tick label style={font=\scriptsize, text=cleersub},
        scaled y ticks=false, yticklabel style={/pgf/number format/1000 sep={\mathord{,}}},
        xlabel={Batch size: pruned (full model)}, ylabel={Throughput per GPU (TPS)},
        label style={font=\footnotesize, text=cleerink},
        legend style={at={(0.5,1.03)}, anchor=south, legend columns=2, draw=none, fill=none,
                      font=\scriptsize, text=cleerink,
                      /tikz/every even column/.append style={column sep=12pt}},
        legend cell align=left,
        legend image code/.code={\fill[#1] (0cm,-0.09cm) rectangle (0.22cm,0.09cm);},
        error bars/y dir=both, error bars/y explicit,
        error bars/error bar style={cleerink!55, line width=0.5pt},
        error bars/error mark options={rotate=90, mark size=1.5pt, cleerink!55},
    ]
    \addplot[fill=cleerorange, draw=none] coordinates {(0,2362) +- (0,24) (1,3839) +- (0,42) (2,4783) +- (0,477) (3,5761) +- (0,263) (4,6721) +- (0,36)};
    \addlegendentry{Pruned (4 experts, 1 GPU)}
    \addplot[fill=cleerocean, draw=none] coordinates {(0,2199) +- (0,45) (1,3567) +- (0,89) (2,4956) +- (0,130) (3,5799) +- (0,45) (4,6419) +- (0,281)};
    \addlegendentry{Full (4 experts/GPU, 8 GPUs)}
    \node[pct] at (axis cs:0,2386) {+7.4\%};
    \node[pct] at (axis cs:1,3881) {+7.6\%};
    \node[pct] at (axis cs:2,5261) {\textminus3.5\%};
    \node[pct] at (axis cs:3,6024) {\textminus0.7\%};
    \node[pct] at (axis cs:4,6757) {+4.7\%};
    \end{axis}
    \end{tikzpicture}
    \caption{Per-GPU throughput comparison between the pruned GPT-OSS-20B proxy (1 GPU, 4 experts) and the full model (8 GPUs, 4 experts per GPU). Labels show the pruned model's difference relative to the full model; error bars show variation across three runs.}
    \label{fig:5}
\end{figure}
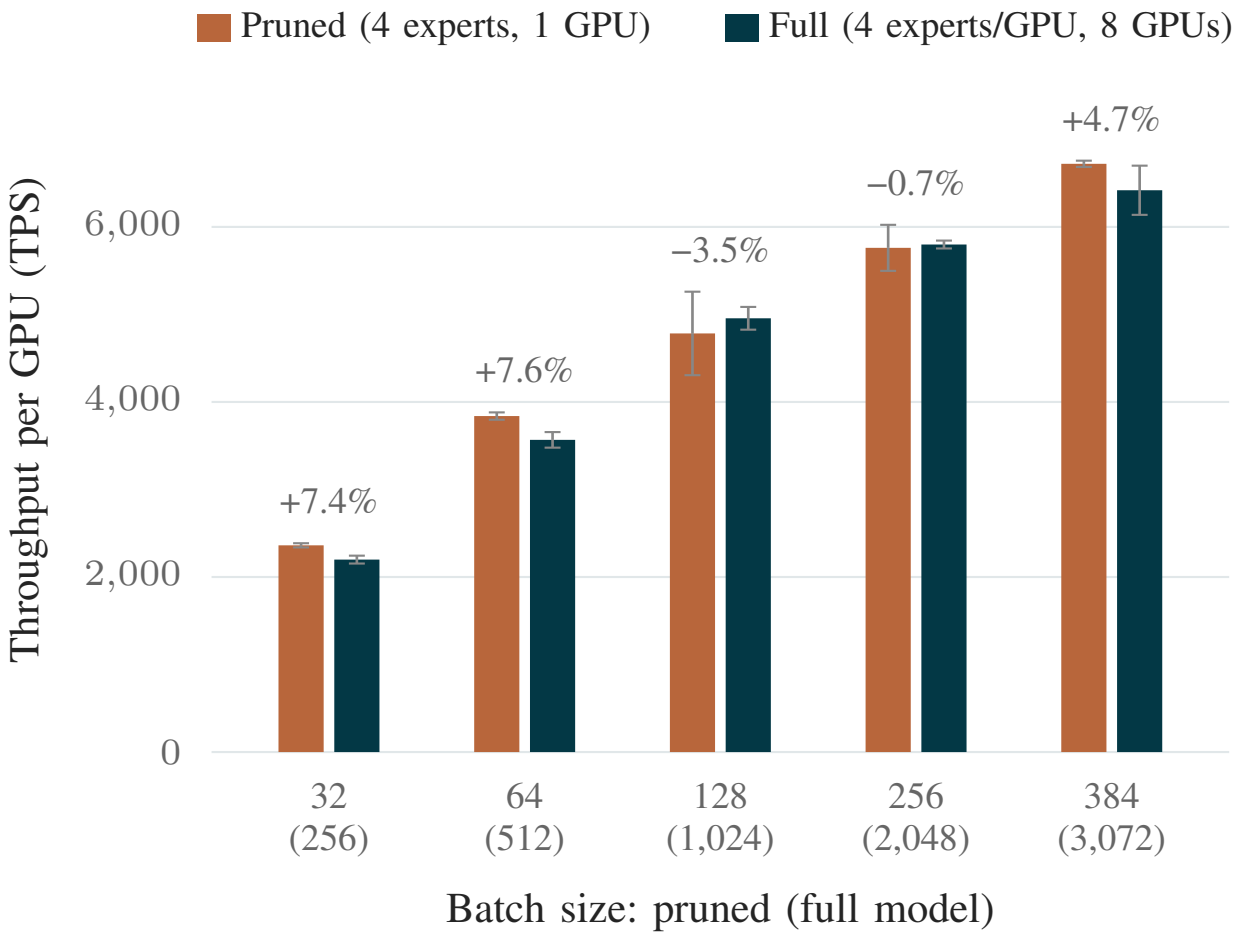

These two evaluations demonstrate that active-parameter pruning reliably reproduces the throughput and latency profiles of production MoE serving and consequently their power draw mechanisms. By matching per-GPU expert serving conditions rather than deploying full clusters, the pruned models serve as reliable proxies across the remainder of our evaluation pipeline. This allows us to empirically measure power draw and energy consumption under realistic serving conditions that would otherwise require access to hundreds of accelerators and compute budgets that are inaccessible to researchers.

\subsection{Operational Limitations}

While our setup simulates the arithmetic workload and expert routing of large-scale deployments, it does not fully reproduce the caching infrastructure used by AI providers. In production, providers sustain stable throughput across longer inputs by deploying large server pools, reusing prompt caches across concurrent users, and offloading inactive KV caches to host memory or external storage.

Lacking this external cache-offloading infrastructure, our local node saturates its memory quickly as prompt length increases. Consequently, our pruned models align most closely with API telemetry at short prompt lengths (around 100 tokens), where cache overhead remains small. We thus anchor our baseline energy estimates to the 100-token setting, while using the 500- and 1{,}000-token configurations to characterize the node's memory-bandwidth limits. 


\section{Mapping: Clustering Architectures}\label{sec_clustering-architectures}

As stated previously, estimating the energy demands of closed AI models requires bounding three unobservable variables: model architecture (active parameters), hardware infrastructure (type and number of accelerators), and deployment conditions (average concurrency level and expert parallelism). In this step, we address the first two variables by conducting clustering for proxy matching and inferring hardware type. 

\subsection{Estimating Closed Model
Size}\label{subsec_estimating-closed-model-size}

While the parameter counts of open-weight AI models are disclosed in their accompanying technical reports and model cards, those of closed models remain closely guarded by the companies that develop them. Moreover, estimating an exact parameter count is fundamentally impossible from black-box observations, as AI models vary widely in their attention mechanisms, dimensions, and sparsity patterns. More importantly, an exact parameter count offers little practical value when the underlying weights cannot be tested directly and are accessible only through an API. Instead, this first stage establishes a grounded working range of active and total parameter counts. The primary objective of our clustering pipeline is therefore not point estimation of the number of parameters but to identify representative proxy architectures for each closed model from our empirically benchmarked pool.

\begin{figure}
    \centering
    \begin{tikzpicture}
    \begin{axis}[cleer,
        scale only axis, width=0.58\linewidth, height=5.0cm,
        xbar, bar width=4.6pt,
        xmin=0.00, xmax=1.12, ymin=-0.6, ymax=9.6,
        ytick={9,8,7,6,5,4,3,2,1,0}, yticklabels={{API Price},{Omniscience Accuracy},{SciCode},{Intelligence Index},{Terminal-Bench Hard},{Humanity's Last Exam},{Context Window},{GPQA Diamond},{Omniscience Non-Halluc.},{Launch Year}},
        yticklabel style={text=cleerink},
        xtick={0,0.25,0.5,0.75,1}, xticklabel style={/pgf/number format/fixed},
        xmajorgrids,
        xlabel={Pearson correlation},
        nodes near coords, nodes near coords style={font=\tiny, text=cleerink, /pgf/number format/fixed, /pgf/number format/precision=2, /pgf/number format/fixed zerofill},
        legend style={at={(0.35,-0.19)}, anchor=north, legend columns=2, /tikz/every even column/.append style={column sep=6pt}},
        legend image code/.code={\draw[#1] (0cm,-0.08cm) rectangle (0.25cm,0.08cm);},
        reverse legend,
    ]
    \addplot[fill=cleerorange, draw=none] coordinates {(0.79,9) (0.73,8) (0.67,7) (0.65,6) (0.60,5) (0.50,4) (0.45,3) (0.44,2) (0.50,1) (0.25,0)};
    \addlegendentry{Active parameters}
    \addplot[fill=cleerocean, draw=none] coordinates {(0.82,9) (0.79,8) (0.65,7) (0.65,6) (0.56,5) (0.51,4) (0.49,3) (0.47,2) (0.44,1) (0.33,0)};
    \addlegendentry{Total parameters}
    \end{axis}
    \end{tikzpicture}
    \caption{Pearson correlation of the top 10 benchmark and pricing variables against total and active parameter count across the 40 open-weight models in the stage-1 donor pool.}
    \label{fig:7}
\end{figure}
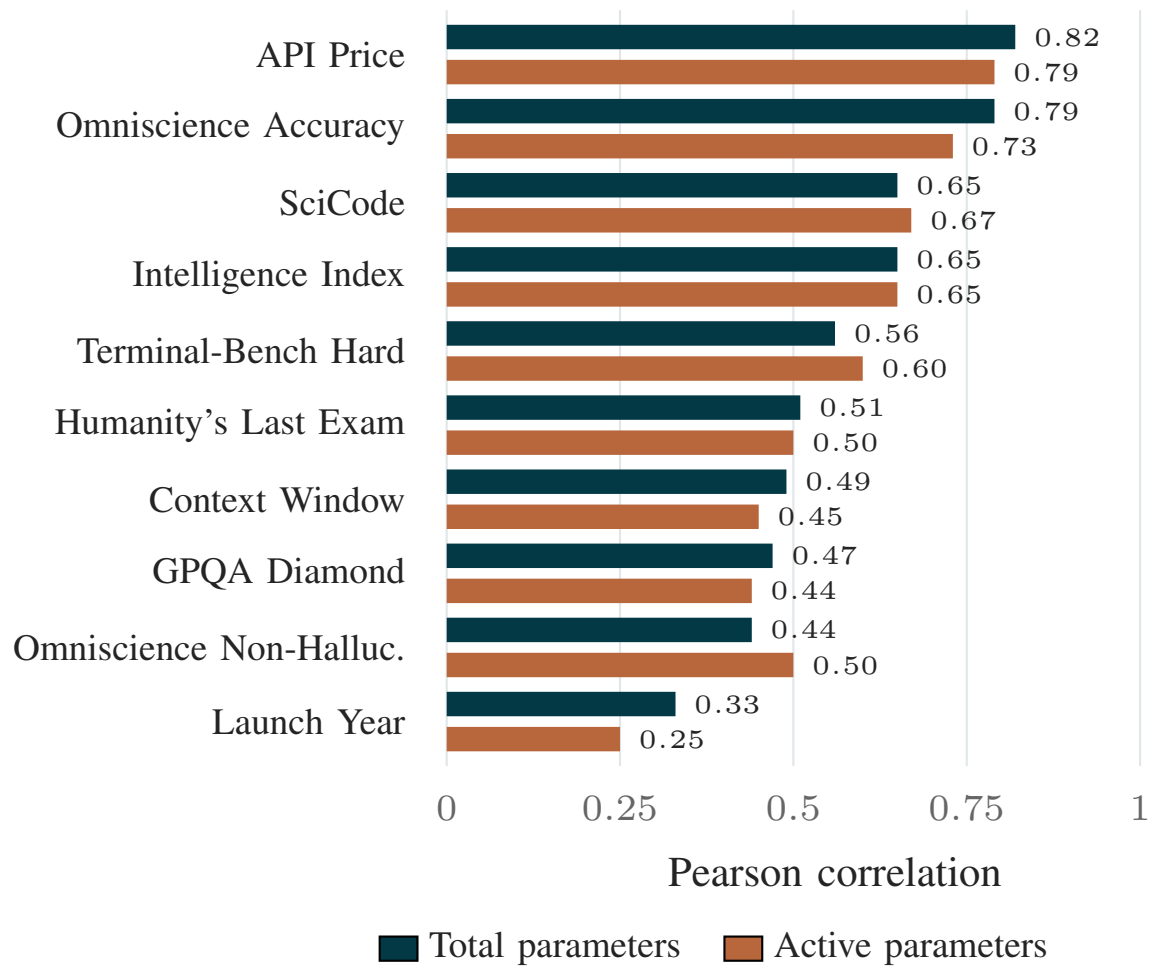

In order to make this estimation, we carried out an in-depth analysis of the correlation between observable factors such as pricing, context window, benchmark performance, and model size, sourced from Artificial Analysis~\cite{artificialanalysis} for 40 frontier open-weight models. As shown in Figure~\ref{fig:7}, accuracy on the Omniscience Accuracy benchmark~\cite{jackson2025omniscience} and API pricing showcase the highest correlation with the active and total number of parameters ($r = 0.73$ and $r = 0.79$, respectively, for active parameters), followed by general capability benchmarks. Conversely, domain-specific or narrow evaluations such as SciCode~\cite{tian2024scicode} ($r = 0.65$), Terminal-Bench Hard~\cite{merrill2026terminalbenchbenchmarkingagentshard} ($r = 0.56$), and Humanity's Last Exam~\cite{phan2025humanityslastexam} ($r = 0.51$) exhibit substantially lower correlations with active parameter scale. 

Although pricing correlates strongly within the dataset, this relationship breaks down for closed models, as closed API pricing frequently shifts due to venture subsidization, competitive price wars, or sudden adjustments. Similarly, standard benchmarks prove unreliable because accuracy shifts significantly across reasoning levels where a small model using maximum reasoning can match the benchmark score of a much larger model evaluated at a lower reasoning level, distorting the link between score and parameter size. In contrast, Omniscience evaluates factual knowledge retention~\cite{jackson2025omniscience}, which extra reasoning cannot manufacture even with additional verbosity. Because knowledge capacity scales directly with the number of parameters, Omniscience accuracy remains stable across reasoning levels and strongly correlated with active and total parameters, making it the most reliable observable anchor for estimating closed models' size.

For the first stage of clustering, we rely on the full dataset of 40 open-weight models. To account for architectural advancements across model generations, we couple Omniscience accuracy with launch date and context window, since newer architectures manage to achieve higher parameter efficiency, retaining more knowledge per parameter over time, while window size reflects improvements in attention mechanisms and memory scaling. Each model $i$ is thus represented by $\mathbf{x}_i = (a_i,\ \log_{10} c_i,\ t_i)$, where $a_i$ is Omniscience accuracy, $c_i$ the context window, and $t_i$ the fractional launch year. We use these three features for a distance-weighted $k$-nearest-neighbor estimation: features are standardized across the open-weight pool, and the distance between a closed model $q$ and an open-weight model $i$ is:
\begin{equation}
d(q, i) = \sqrt{\sum_{j=1}^{3} \left( w_j \left( z_{q,j} - z_{i,j} \right) \right)^2}, \qquad \mathbf{w} = (1.0,\ 0.1,\ 0.05),
\label{eq:stage1_dist}
\end{equation}
where $\mathbf{z}$ denotes the standardized features. The parameter count of $q$ is then estimated as the inverse-distance-weighted mean over its $k = 5$ nearest open-weight models,
\begin{equation}
\hat{N}_q = \sum_{i=1}^{k} \frac{d_i^{-4}}{\sum_{j=1}^{k} d_j^{-4}}\, N_i ,
\label{eq:stage1_est}
\end{equation}
where $d_i = d(q, i)$ is the distance to the $i$-th nearest open-weight model, $N_i$ its known parameter count, and $\hat{N}_q$ the resulting estimate for the closed model, computed separately for active and total parameters. As reflected in the grid-search-selected $\mathbf{w}$, standardized Omniscience accuracy serves as the dominant feature, while launch year and log-transformed context window provide secondary regularization.

\definecolor{cleerteal}{HTML}{2B6572}
\definecolor{cleercoral}{HTML}{E08452}

\subsection{Finding Nearest (Open-weight) Neighbors}\label{finding-nearest-open-neighbors}

The purpose of the second stage of our process is to find the five closest open-weight models that can mirror the behavior of a closed model. At this stage, we match each closed model against the 16 tested open-weight donors within a standardized feature space of log active parameters, log total parameters, and Omniscience accuracy. We match against the 16 instead of the full list of 40 models to match closed models to tested configurations instead of unknown architectures. Possible open-weight proxies are filtered by hardware era, restricting pre-2025 releases to H200-benchmarked proxies~\footnote{Blackwell GPUs were not deployed at scale before 2025~\cite{shilov2024blackwell}.}, while newer models can freely draw across H200, B200, and B300 configurations. For models missing Omniscience evaluations (such as Claude Opus 3, Opus 4, and Haiku 3.5), we use the accuracy score of their closest same-family sibling by launch year while evaluating all remaining features independently.

For most models, proxy weights follow an inverse-distance formulation across the five nearest neighbors:
\begin{equation}
w_i = \frac{1/d_i}{\sum_{j=1}^{5} 1/d_j},
\label{eq:idw}
\end{equation}
where $d_i$ is the distance to neighbor $i$.

For the few frontier models whose Omniscience accuracy exceeds the maximum in the open-weight pool, such as Claude Fable 5, we instead assign the closest proxy a weight that grows with the distance past this ceiling:
\begin{equation}
w_1 = 1 - 0.5\, e^{-\delta/\tau},
\label{eq:saturating}
\end{equation}
where $\delta$ is the closed model's accuracy in excess of the pool maximum, and $\tau$ sets how quickly weight concentrates (the accuracy gap between the two closest donors in stage~1, and the accuracy range of the open-weight pool in stage~2). The remaining weight $1 - w_1$ is split among the other four proxies in proportion to Eq.~\ref{eq:idw}. This is necessary because, beyond the ceiling, all donors are similarly distant, and inverse-distance weights flatten, so a model further past the ceiling would paradoxically draw more evenly on lower-tier proxies than one just above it. Under Eq.~\ref{eq:saturating}, the closest proxy receives half the weight at the ceiling, and its share rises steadily toward one as the closed model moves further beyond it.

Finally, donors are restricted by size tier (large, small, or unclassified), with large and small models matched only within their tier, while unclassified architectures can match with any model. This filter does not drive the estimate itself but preserves ordering across tiers, preventing outliers such as a small model with an architectural innovation that inflates its benchmark score from being matched to frontier-scale donors (e.g., to keep Claude Haiku matching with small donors such as Qwen3 30B and Claude Opus with large models such as Kimi K3, while models such as Sonnet, Terra, and Gemini-Flash remain unclassified to avoid speculation).

To evaluate pipeline reliability under realistic conditions, we run a leave-one-out cross-validation (LOO-CV) over the 40 open-weight models in the donor pool whose parameter counts are known. Each model is held out and treated as if it were closed, where its size is first estimated in Stage~1 from the remaining models and then matched against the Stage~2 donors (excluding itself if it is a donor). A prediction is counted as covered if the model's true active parameter count falls within the range spanned by its five matched proxies. Excluding the four donors that sit at the edge of their size class, which no set of neighbors can bracket by construction, the pipeline achieves 92\% coverage (33 of 36), with a median absolute error of 21\% in active parameters.

Additionally, to evaluate the robustness of the matching, we assign to it a confidence score based on how tightly it sits among the open-weight donors. We compare the closed model's average distance from its five proxies against the pairwise distances between all 16 donors, which describe how far apart donors typically sit from one another. A score near 1 means a closed model sits closer to its proxies than almost any two donors sit to each other, indicating a robust match, while a score near 0 means it lies further than most pairs, marking it as less robust. Generally, scores around $0.5$ or above mean a model sits closer to its proxies than the median, which we treat as a well-supported match.

As we show in Table~\ref{tab:proxy-donors}, for each closed model, the output is the five nearest open architectures and their individual weights, alongside a confidence score. By anchoring each closed model to these proxies, we bound the two unobservable variables (architecture and hardware), reducing a search across the entire matrix of possible deployment configurations into a representative subset of five proxy architectures.

\begin{table*}[ht!]
\centering
\caption{A sample of closed models with their top five proxy donors, donor weights, and overall confidence.}
\label{tab:proxy-donors}
\begin{tabular}{lcccccc}
\toprule
Model & Confidence & Proxy 1 & Proxy 2 & Proxy 3 & Proxy 4 & Proxy 5 \\
\midrule
Claude Haiku 4.5 & 0.679 & Qwen3 30B & GPT-OSS-20b & Qwen3 Next 80B A3B & Gemma 4 26B A4B & GPT-OSS-120B \\
                 &       & (0.322)   & (0.317)     & (0.137)            & (0.137)         & (0.087) \\
\midrule
GPT-5.5          & 0.467 & Kimi K3   & DeepSeek V4 Pro & Kimi K2.6 & DeepSeek V3 0324 & MiMo-V2.5-Pro \\
                 &       & (0.567)   & (0.185)         & (0.121)   & (0.066)          & (0.061) \\
\bottomrule
\end{tabular}
\end{table*}

\section{Projecting: From Latency to Power}\label{sec_projecting}

Since observable API telemetry provides metrics such as TPS (which reflects decode throughput or how many tokens are generated per second) and TTFT (which is the time it takes the model to process the input prompt), bounding the energy cost can be reduced to estimating the average power draw per request. The mapping stage described in the previous section constrained the first two variables, significantly narrowing the number of possible configurations. However, each assigned proxy has been tested on a variety of configurations across accelerator counts and types and batch sizes, leading to a wide variety in power draw profiles. The projection step further bounds the third and second variables, i.e., the concurrency level and number and type of accelerators, by projecting observed latencies on the throughput and power curves.

\subsection{Fitting Latency and Power
Curves}\label{subsec_fitting-latency}

For every model tested on a specific expert parallelism level and hardware type and number, we fit two smooth, monotonic curves across measured batch sizes for decode TPS and power draw. These curves are strictly confined to the empirically measured batch sizes with no extrapolation. For power draw, instead of relying on the average, we use the minimum, average, and peak system power draw observed to account for the variance in power during generation.

For closed models, we use telemetry from Artificial Analysis spanning September 15, 2025, to August 20, 2026, which reports per-model output TPS and TTFT across reasoning levels and five percentiles ($P_5$ through $P_{95}$)~\cite{artificialanalysis}. For each closed model, decode speeds are averaged across query-length buckets and observation dates while strictly preserving the percentiles, providing the empirical latency targets required for curve inversion. Only observations from each model's primary provider were used (e.g., DeepSeek V3 only from the official DeepSeek API), so as to reduce confounding across providers serving the same model. For TPS, we preferentially use the non-reasoning variant of each model and, when none is available, fall back to its lowest reasoning level. TTFT, however, is contaminated by reasoning time for reasoning variants~\footnote{Artificial Analysis does not distinguish TTFT from reasoning time, leading to inflated TTFT values for reasoning variants.}; in these cases, we instead adopt the TTFT of the model's closest non-reasoning neighbor (e.g., a preceding version or an adjacent model in the same family), since input-processing time is highly comparable among models within the same family~\cite{artificialanalysis2026comparison}.

\subsection{Projecting Closed Models' TPS on Empirical
Configurations} \label{subsec_projecting-closed-models}
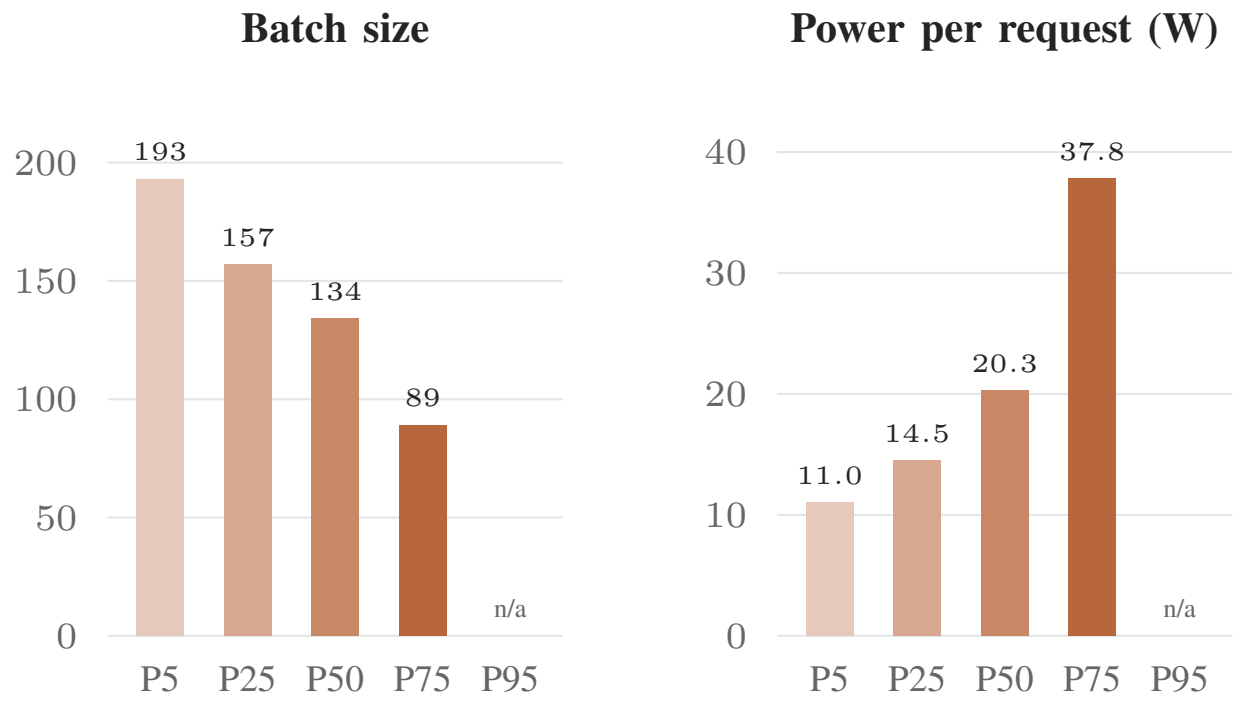
\begin{figure}
    \centering
    \begin{tikzpicture}
    \pgfplotsset{bp/.style={cleer,
        scale only axis, width=0.34\linewidth, height=3.6cm, xmin=-0.6, xmax=4.6, ymin=0,
        xtick={0,1,2,3,4}, xticklabels={P5,P25,P50,P75,P95},
        ymajorgrids,
        title style={font=\footnotesize\bfseries, text=cleerink, text height=1.6ex, text depth=0.4ex, yshift=-2pt},
        every axis plot/.append style={ybar, bar width=9pt, bar shift=0pt, draw=none, nodes near coords,
            nodes near coords style={font=\tiny, text=cleerink}}}}
    \begin{axis}[bp, title={Batch size}, ymax=230, ytick={0,50,100,150,200}]
        \addplot[fill=cleerO1] coordinates {(0,193)};
        \addplot[fill=cleerO2] coordinates {(1,157)};
        \addplot[fill=cleerO3] coordinates {(2,134)};
        \addplot[fill=cleerO4] coordinates {(3,89)};
        \node[font=\tiny, text=cleersub, above] at (axis cs:4,0) {n/a};
    \end{axis}
    \begin{axis}[bp, title={Power per request (W)}, ymax=45, ytick={0,10,20,30,40}, xshift=0.50\linewidth,
                 nodes near coords style={font=\tiny, /pgf/number format/fixed, /pgf/number format/precision=1, /pgf/number format/fixed zerofill}]
        \addplot[fill=cleerO1] coordinates {(0,11.0)};
        \addplot[fill=cleerO2] coordinates {(1,14.5)};
        \addplot[fill=cleerO3] coordinates {(2,20.3)};
        \addplot[fill=cleerO4] coordinates {(3,37.8)};
        \node[font=\tiny, text=cleersub, above] at (axis cs:4,0) {n/a};
    \end{axis}
    \end{tikzpicture}
    \caption{Donor-weighted average deployment batch size and power draw per request needed to match Claude Sonnet 4.5's throughput at each percentile (P5--P75; P95 unmatched).}
    \label{fig:10}
\end{figure}

Because the tested models serve as empirical proxies rather than direct replicas of closed models, the objective of this step is not to estimate the exact average power draw of a closed model; rather, it is to determine the power draw profile of a model's proxies when they are operating at similar throughput or speed. Therefore, for each TPS percentile $p$ of a closed model, we invert each proxy configuration's fitted throughput curve to solve for the batch size required to match that speed, and read the power curve at that batch size to obtain the power draw per request:
\begin{equation}
B^*_c = \mathrm{TPS}_c^{-1}(\mathrm{TPS}_p), \qquad P_c = \frac{P_c^{\text{sys}}(B^*_c)}{B^*_c},
\label{eq:inversion}
\end{equation}
where $c$ denotes a configuration (proxy, EP degree, and hardware) and $P_c^{\text{sys}}$ its total system power. If multiple configurations from the same proxy reproduce the target TPS (e.g., GLM-4.7 on EP4 and EP8 B200), their values are averaged; across proxies, results are combined using their distance weights, renormalized over the proxies that matched, as showcased in Figure~\ref{fig:10}:
\begin{equation}
P_p = \sum_{i \in \mathcal{M}_p} \frac{w_i}{\sum_{j \in \mathcal{M}_p} w_j}\, \bar{P}_i,
\label{eq:power_agg}
\end{equation}
where $\mathcal{M}_p$ is the set of proxies matching percentile $p$ and $\bar{P}_i$ the average over proxy $i$'s matching configurations. This is applied separately to the minimum, average, and peak power curves to obtain a range. In case a percentile does not match any proxy, it is omitted from the next step instead of being extrapolated.
To prevent impossible matches such as large models matching a low-concurrency configuration on a small cluster, we enforce an EP floor anchored to DeepSeek V3 deployment conditions, which provide the most information for real-life AI model deployment. Since DeepSeek V3 TPS was considered low compared to its closed counterparts (e.g., around 20 tokens per second compared to GPT-4o's 150), its baseline configurations ($\text{EP} = 4$ for 37B active parameters on Hopper GPUs) define a structural lower bound:

$$\text{EP}_{\min} = \text{EP}_{\text{ref}} \times \left(\frac{N_{\text{active}}}{N_{\text{ref}}}\right) \times \gamma_{\text{prec}}$$

where $\text{EP}_{\text{ref}} = 4$, $N_{\text{ref}} = 37\,\text{B}$, and $\gamma_{\text{prec}} = 0.5$ on Blackwell hardware (B200/B300) to account for native 4-bit tensor precision scaling versus the 8-bit on Hopper (H200).

Additionally, following the boundaries established in Section~\ref{sec_clustering-architectures}, models launched before 2025 are strictly confined to Hopper accelerators, since they were the only accelerators that were widely available at the time. For models launched in 2025 or later, we allow free-roaming across all tested hardware; if an accelerator configuration can physically reach the target speed within valid batch sizes, there is no empirical reason to exclude it from the estimation.

The final output of this step is an operational power draw range (in terms of minimum, average, and peak) for each latency percentile. With this step, all three unobservable variables are bounded based on empirical testing and realistic deployment conditions. Using these bounds, the power draw variable is reduced to a range that enables the direct calculation of energy per token in Section~\ref{sec_distributing}.

\section{Distributing: From Power Draw to Energy per
Token}\label{sec_distributing}
Once the power range is established across percentiles, the final step combines latency and power draw to estimate the total energy consumed per input and output token, for each closed model.

For model outputs, energy per token is computed directly as $E_{\text{output}} = P_{\text{req}} \times (1/\text{TPS}) / 3600$, using the measured power and decode throughput at each percentile. For input tokens, raw TTFT cannot be divided directly by prompt length because it includes fixed initialization, queueing, and network latency. Instead, we regress TTFT against query length across Artificial Analysis's three query buckets (100, 1,000, and 10,000 tokens); the resulting slope $\beta$ isolates the marginal prefill time per input token, yielding an input energy of $E_{\text{input}}=P_{\text{req}} \times \beta / 3600$. As we noted above, the prefilling stage is usually compute-bound and draws higher power than the decoding stage; however, by using a range instead of a single power draw value, we account for these differences.

We evaluate these values across all percentiles ($P_5$, $P_{25}$, $P_{50}$, $P_{75}$, $P_{95}$) and aggregate them using weights derived from standard normal distribution densities ($w = [0.082, 0.258, 0.320, 0.258, 0.082]$). In practice, substituting these weights with an empirical percentile distribution yields negligible differences in final token energy. Standard deviations are derived from the spread between the minimum and maximum proxy power curves. For each percentile $p$, we set $\sigma_p = (E_p^{\max} - E_p^{\min})/3.92$, treating the min--max proxy envelope as an approximate 95\% interval of a normal distribution as a modeling convention.

These are then pooled across percentiles as the root of the weighted variances, $\sigma = \sqrt{\sum_p w_p \sigma_p^2}$, using the same normal-density weights $w_p$. Crucially, we do not include percentile latency variance in the final standard deviation since this variance becomes virtually negligible as token volume $n$ scales. For cached prompt tokens, we scale non-cached input energy by the empirical cache-hit price ratio ($E_{\text{input}} \times \alpha_{\text{cache}}$). 

Finally, Table~VI traces the provenance of each step across the pipeline, indicating whether it is directly measured, estimated, or inferred, culminating in the energy-per-token estimates produced in this step.

For Gemini models, we adopt a different approach, calibrating against Google's disclosures due to the lack of access to TPUs, the primary chips used for Gemini inference. The full methodology is in Appendix B

To validate the full pipeline, we treat each open-weight model with measured energy as if it were closed, i.e., the model is held out of both clustering stages: its active and total parameters are estimated in Stage~1, and its proxies are selected in Stage~2 without it. Its $P_5$--$P_{95}$ per-request throughput, taken from our own measurements, then replaces the Artificial Analysis percentiles, and the projection and distribution steps are applied exactly as for closed models. Excluding the four models whose active size lies outside their eligible proxy pool, 75\% of models fall within the reported proxy interval and all fall within a factor of $2\times$ of their measured energy, despite the pipeline observing only per-request latency. The geometric-mean bias is $1.13\times$, with over- and underestimates evenly split, demonstrating the robustness of the framework.

\section{Results Analysis and Discussion}\label{sec_benchmark}

The final output of the CLEER framework is the \emph{average energy consumption} per output and input token (both cached and uncached) alongside its standard deviation—based on this, we can directly evaluate the efficiency of closed models.
\vspace{-1EM}

\subsection{Exploratory Data Analysis: Expert Parallelism, Throughput, and Power}\label{subsec_results-scaling}

\begin{figure}
    \centering
    \begin{tikzpicture}
    \begin{axis}[cleer,
        scale only axis, width=0.78\linewidth, height=4.6cm,
        xmin=-0.15, xmax=3.15, ymin=0.8, ymax=6.65, ytick={1,2,...,6},
        xtick={0,1,2,3}, xticklabels={EP1,EP2,EP4,EP8},
        ymajorgrids,
        xlabel={Expert-parallelism degree}, ylabel={Ratio to EP1},
        legend style={at={(0.5,-0.26)}, anchor=north, legend columns=3, /tikz/every even column/.append style={column sep=6pt}},
    ]
    \addplot[cleersub, dotted, forget plot] coordinates {(-0.15,1) (3.15,1)};
    \addplot[cleerB1, line width=1.1pt, mark=*, mark size=1.6pt] coordinates {(0,1.000) (1,1.035) (2,1.203) (3,1.339)};
    \addlegendentry{Batch 32}
    \addplot[cleerB2, line width=1.1pt, mark=square*, mark size=1.6pt] coordinates {(0,1.000) (1,1.046) (2,1.329) (3,1.560)};
    \addlegendentry{Batch 64}
    \addplot[cleerB3, line width=1.1pt, mark=triangle*, mark size=1.6pt] coordinates {(0,1.000) (1,1.179) (2,1.563) (3,1.861)};
    \addlegendentry{Batch 128}
    \addplot[cleerB4, line width=1.1pt, mark=diamond*, mark size=1.6pt] coordinates {(0,1.000) (1,1.346) (2,2.001) (3,2.630)};
    \addlegendentry{Batch 256}
    \addplot[cleerB5, line width=1.1pt, mark=pentagon*, mark size=1.6pt] coordinates {(0,1.000) (1,1.510) (2,2.514) (3,3.333)};
    \addlegendentry{Batch 384}
    \addplot[cleerorange, line width=1.6pt, dashed, mark=diamond*, mark size=2pt, mark options={solid}] coordinates {(0,1.000) (1,1.718) (2,3.118) (3,6.161)};
    \addlegendentry{Average power}
    \end{axis}
    \end{tikzpicture}
    \caption{Decode throughput (solid, by batch size) and average system power (dashed) relative to each model's own EP1 baseline, averaged equally across B200, B300, and H200.}
    \label{fig:6}
\end{figure}
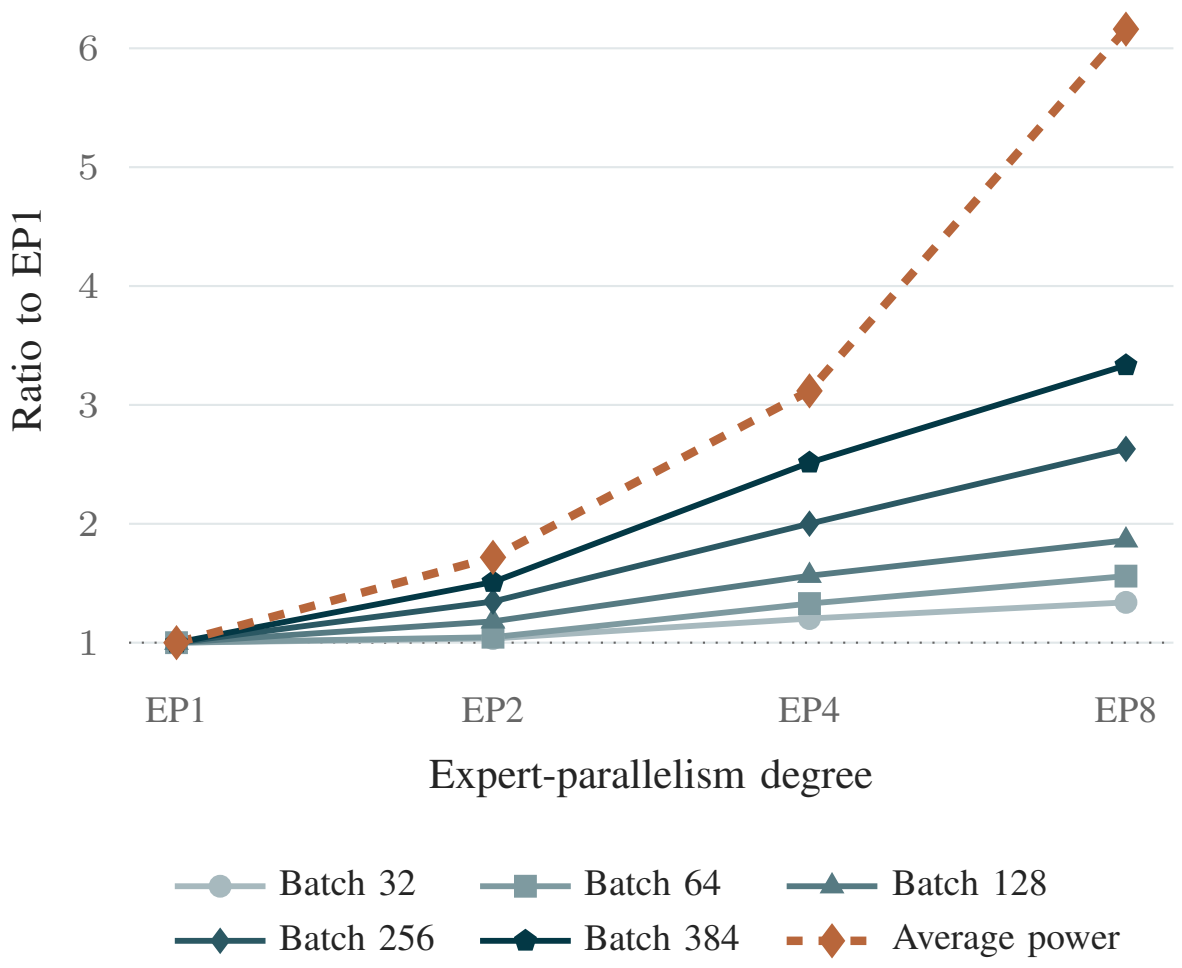

Our initial observations show that, across all tested configurations, throughput increases as the model is deployed on more GPUs, but power draw increases faster (Figure~\ref{fig:6}). As a result, tokens per watt-hour decline even as throughput rises. In other words, scaling across GPUs reaches a clear inflection point: initially, the throughput gain from additional GPUs is large enough to justify the extra power draw, but beyond that point, throughput gains diminish while power continues to climb with every added GPU, steadily reducing overall efficiency.
For instance, moving the same model from EP1 (one GPU) to EP8 (eight GPUs) increases throughput by 1.34$\times$ at a batch size of 32 and by up to 3.33$\times$ at a batch size of 384. Over the same range, total system power draw increases by up to 6.16$\times$. Because power scales faster than throughput, tokens per watt-hour decline steadily as expert parallelism increases, regardless of batch size. Scaling across accelerators beyond this threshold is therefore counterproductive, yielding progressively less efficient deployments.

\vspace{-1EM}

\subsection{Exploratory Data Analysis: Aggregate Throughput and Power Draw}\label{subsec_results-scaling}

As expected, across all of the configurations,  small models managed to reach higher aggregate throughput at a fraction of the power draw that larger models need to reach lower throughput on the same hardware. Notably, Gemma-4, with 26B total and 4B active parameters, achieved a peak aggregate throughput of 35,310 TPS and 91 per request, while drawing around 360W per GPU from 8 B300 GPUs (1100W TDP). Qwen3-Next, with 80B total and 3B active parameters, reached 34,218 aggregate TPS (89 per request), drawing around 450W per GPU from 5 B300s. On the other hand, Kimi K3, the largest model in our pool with 2.8T total parameters, only managed to reach 9,407 aggregate TPS (24 per request) across 8 B300 GPUs while almost saturating them, i.e., drawing around 970W per GPU, nearing the TDP of the GPUs.

\vspace{-1EM}

\subsection{Exploratory Data Analysis: Closed-Models Per-Token Energy Consumption Results}\label{subsec_results-scaling}

\begin{figure}
    \centering
    \includegraphics[width=1\linewidth]{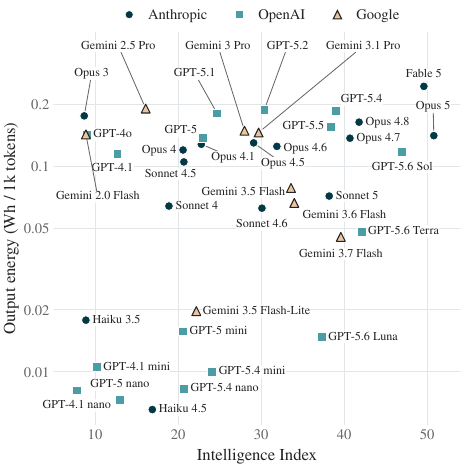}
    \caption{Estimated output energy per token versus Artificial Analysis Intelligence Index for closed models, colored by provider (log scale).}
    \label{fig:intelvsenergy}
\end{figure}

Energy per output token provides a common basis for comparing models both within and across providers. Within each model family, flagship models consistently consume more energy per token than their smaller counterparts, as shown in Figure~\ref{fig:intelvsenergy}. For instance, our estimates show that Claude Opus 5 draws roughly 2× the output energy of Claude Sonnet 5, while GPT-5.6 Terra requires 3.3× that of GPT-5.6 Luna. However, models have grown substantially more efficient across generations of the same model tier; e.g., from Claude Opus 3 to Opus 5, intelligence expanded nearly sixfold (from 8.7 to 50.8), while per-token energy dropped by roughly 20\%. Additionally, flagship models' energy profiles are comparable across providers, as with Claude Opus 5 and GPT-5.6 Sol, which are within four intelligence points of each other (50.8 vs. 47.0), while Opus 5 draws roughly 1.2× more energy per output token. Yet across all closed models, intelligence remains a weak predictor of energy consumption ($r$ = 0.30), showcasing that the energy profile is driven by the deployment conditions (e.g., accelerator type, precision, operational batch size) as much as it is driven by performance and model size.

\subsection{How Should We Evaluate AI?}

While calculating joules per output token can give interesting insights into relative model performance, simply ranking models across different providers by energy consumption per token does not paint the full picture, since per-token rankings ignore verbosity (i.e., the number of tokens a model uses to respond to a query) or the total volume of tokens the model generates on average. For instance, Claude Sonnet 5, although it has a lower energy cost per token, generates on average 60\% more tokens than Claude Opus 5, narrowing the total energy consumption gap between the models. Other metrics have been proposed, such as intelligence per watt~\cite{saadfalcon2026intelligencewattmeasuringintelligence}, which can allow comparisons with models across different hardware and constraints (e.g., local vs cloud inference). However, calculating this can also result in a biased evaluation, since larger models will generally draw more power and smaller models will perform worse on benchmarks. Most importantly, this type of benchmark will showcase which model can use the least amount of resources for intelligence but would not provide insights into which model to use.

We therefore propose that the correct question is not which model has the lowest absolute energy or which model has the highest intelligence per watt-hour, but rather, \emph{for a task of a given type and complexity, is there an alternative model that completes the job with less time, lower cost, and lower energy}? 

In our analysis, we focus on a single performance variable, which is evaluated using either the Intelligence Index~\cite{artificialanalysis2026intelligence} or the Coding Index from Artificial Analysis~\cite{artificialanalysis2026codingagents}. The Intelligence Index is a composite benchmark of ten state-of-the-art evaluations, such as Humanity's Last Exam and SciCode, to provide a holistic measure of AI capabilities across mathematics, science, coding, and reasoning. The Agentic Coding Index is a composite benchmark of three frontier benchmarks (DeepSWE v1.1~\cite{huang2026deepswemeasuringfrontiercoding}, Terminal-Bench-4.0, and SWE-Atlas-QnA~\cite{raghavendra2026sweatlasbenchmarkingcoding}) to measure the real-world performance of coding agents on software engineering tasks. These two benchmarks are used for models' performance because of their representativeness of the performance of models across a variety of benchmarks utilizing different skills and knowledge.

For resources, we rely on three axes: financial cost, latency, and energy consumption. Cost is taken directly from the average cost per task reported in the Artificial Analysis Intelligence Index ($C_{\text{task}}$)~\cite{artificialanalysis}. For latency, we divide the average number of output tokens per task $\bar{N}_{\text{output}}$ by the model's decode throughput, $T_{\text{task}} = \bar{N}_{\text{output}} / \text{TPS}$. Finally, we follow the same logic for energy, multiplying the average output tokens per task by the energy per output token, $E_{\text{task}} = \bar{N}_{\text{output}} \times E_{\text{output}}$~\footnote{We focus strictly on the output phase because models are evaluated on the exact same prompts, keeping input cost relatively identical across the board}. We note that we standardize on each model's maximum reasoning effort to ensure a consistent, apples-to-apples comparison across architectures. While maximum reasoning configurations generate substantially more tokens than medium-effort modes, our analysis focuses on the relative efficiency ratios between models rather than their absolute token counts.

Because this benchmark focuses on identifying whether a more efficient alternative exists for a given level of capability, each model is evaluated strictly against peers that score within 2 points of its intelligence or higher, with intelligence being either general or specific to coding. We then compare the model's energy, financial cost, and execution time against those qualifying peers across all valid weight combinations, varying each variable weight from 0.1 to 0.8 in 0.1 increments to determine whether an alternative delivers equivalent intelligence for fewer total resources regardless of user preference. In addition to locking in intelligence alone, the framework adapts to stricter deployment constraints by locking in cost, latency, or both; in those scenarios, eligible peers must not only match the model's capability tier but also be strictly on par or cheaper, on par or faster, or both, isolating the energy savings achievable for the same level of intelligence.

\providecolor{cleerorange}{HTML}{B8663B}
\providecolor{cleerocean}{HTML}{033845}
\providecolor{cleercool}{HTML}{819CA2}
\providecolor{cleerink}{HTML}{242424}
\colorlet{cleersub}{cleerink!70!white}
\colorlet{cleergrid}{cleerocean!12!white}
\colorlet{cleersoft}{cleercool!60!white}

\begin{figure}
    \centering
    \begin{tikzpicture}
    \begin{axis}[
        scale only axis, width=0.50\linewidth, height=6.8cm,
        xbar, bar width=4.6pt, xmode=log, log origin x=0, log basis x=10,
        xmin=0.05, xmax=2.6, ymin=-0.6, ymax=5.6,
        xtick={0.1,0.2,0.5,1,2}, xticklabels={0.1$\times$,0.2$\times$,0.5$\times$,1$\times$,2$\times$},
        ytick={5,4,3,2,1,0}, yticklabels={{\textbf{GPT-5.6 Luna}\\[-1pt]{\scriptsize\color{cleersub}8.6$\times$ more efficient}\\[-2pt]{\scriptsize\color{cleersub}+7.2 intelligence}},{\textbf{Gemini 3.7 Flash}\\[-1pt]{\scriptsize\color{cleersub}3.4$\times$ more efficient}\\[-2pt]{\scriptsize\color{cleersub}+9.0 intelligence}},{\textbf{Gemini 3.1 Pro}\\[-1pt]{\scriptsize\color{cleersub}3.2$\times$ more efficient}\\[-2pt]{\scriptsize\color{cleersub}\textminus0.4 intelligence}},{\textbf{Gemini 3.6 Flash}\\[-1pt]{\scriptsize\color{cleersub}2.7$\times$ more efficient}\\[-2pt]{\scriptsize\color{cleersub}+3.9 intelligence}},{\textbf{GPT-5.6 Terra}\\[-1pt]{\scriptsize\color{cleersub}2.7$\times$ more efficient}\\[-2pt]{\scriptsize\color{cleersub}+12.0 intelligence}},{\textbf{GPT-5.4}\\[-1pt]{\scriptsize\color{cleersub}1.9$\times$ more efficient}\\[-2pt]{\scriptsize\color{cleersub}+8.9 intelligence}}},
        yticklabel style={align=right, font=\footnotesize, text=cleerink, text width=2.8cm},
        axis lines=left, axis line style={draw=none}, tick style={draw=none},
        xmajorgrids, grid style={cleergrid, line width=0.4pt},
        xticklabel style={font=\scriptsize, text=cleersub},
        xlabel={Per-task ratio to Claude Sonnet 4.6 (log scale)},
        label style={font=\footnotesize, text=cleerink},
        legend style={at={(0.5,1.02)}, anchor=south, legend columns=3, draw=none, fill=none,
                      font=\scriptsize, text=cleerink,
                      /tikz/every even column/.append style={column sep=8pt}},
        legend cell align=left,
        legend image code/.code={\fill[#1] (0cm,-0.08cm) rectangle (0.22cm,0.08cm);},
    ]
    \addplot[fill=cleerorange, draw=none, bar shift=6pt] coordinates {(0.1295,5) (0.5389,4) (0.5388,3) (0.5620,2) (0.3987,1) (1.3670,0)};
    \addplot[fill=cleersoft, draw=none, bar shift=0pt] coordinates {(0.0717,5) (0.3722,4) (0.5224,3) (0.6439,2) (0.5627,1) (0.4507,0)};
    \addplot[fill=cleerocean, draw=none, bar shift=-6pt] coordinates {(0.1717,5) (0.1240,4) (0.1051,3) (0.1396,2) (0.2271,1) (0.2212,0)};
    \legend{Energy, Cost, Time}
    \begin{scope}[every node/.style={font=\tiny, text=cleerink, inner sep=1.5pt}]
    \node[anchor=east, yshift=6pt]  at (axis cs:0.1295,5) {0.13};
    \node[anchor=east, yshift=6pt]  at (axis cs:0.5389,4) {0.54};
    \node[anchor=east, yshift=6pt]  at (axis cs:0.5388,3) {0.54};
    \node[anchor=east, yshift=6pt]  at (axis cs:0.5620,2) {0.56};
    \node[anchor=east, yshift=6pt]  at (axis cs:0.3987,1) {0.40};
    \node[anchor=west, yshift=6pt]  at (axis cs:1.3670,0) {1.37};
    \node[anchor=east]              at (axis cs:0.0717,5) {0.07};
    \node[anchor=east]              at (axis cs:0.3722,4) {0.37};
    \node[anchor=east]              at (axis cs:0.5224,3) {0.52};
    \node[anchor=east]              at (axis cs:0.6439,2) {0.64};
    \node[anchor=east]              at (axis cs:0.5627,1) {0.56};
    \node[anchor=east]              at (axis cs:0.4507,0) {0.45};
    \node[anchor=east, yshift=-6pt] at (axis cs:0.1717,5) {0.17};
    \node[anchor=east, yshift=-6pt] at (axis cs:0.1240,4) {0.12};
    \node[anchor=east, yshift=-6pt] at (axis cs:0.1051,3) {0.11};
    \node[anchor=east, yshift=-6pt] at (axis cs:0.1396,2) {0.14};
    \node[anchor=east, yshift=-6pt] at (axis cs:0.2271,1) {0.23};
    \node[anchor=east, yshift=-6pt] at (axis cs:0.2212,0) {0.22};
    \end{scope}
    \draw[cleerink, line width=0.6pt] (axis cs:1,-0.6) -- (axis cs:1,5.6);
    \end{axis}
    \end{tikzpicture}
    \caption{Per-task energy, cost, and time of the six most efficient peers of Claude Sonnet 4.6, expressed as ratios to Claude Sonnet 4.6 (1$\times$, log scale). Bars left of 1$\times$ indicate the peer uses less.}
    \label{fig:13}
\end{figure}
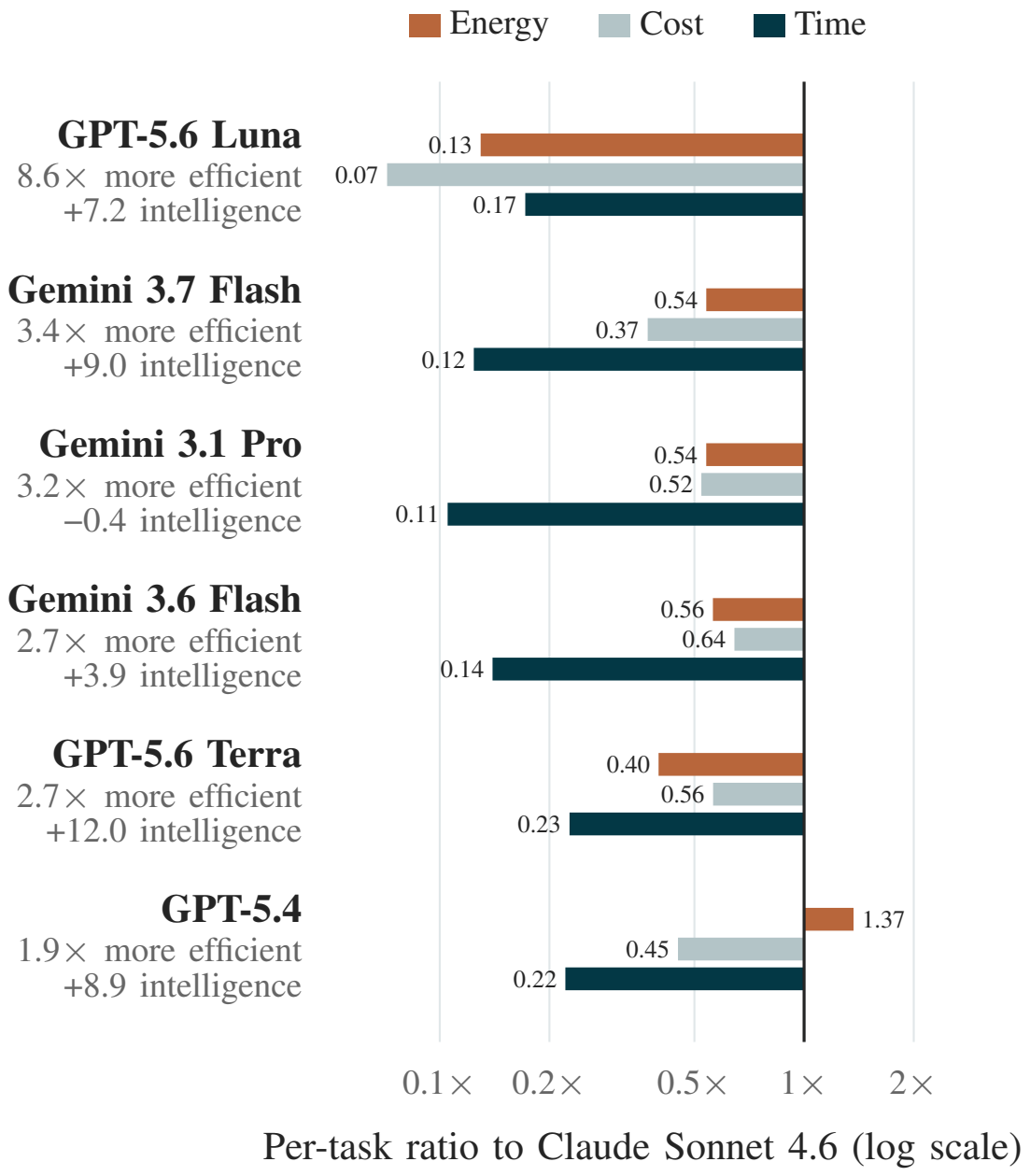

As illustrated in Figure~\ref{fig:13}, Claude Sonnet 4.6 is consistently outperformed by its peers, which achieve equal or greater intelligence while consuming substantially fewer resources. Its most dominant alternative, GPT-5.6 Luna, is 8.6$\times$ more efficient overall, requiring just 13\% of the energy, 7\% of the cost, and 17\% of the execution time per task while scoring 7.2 points higher on the intelligence index. Similarly, peers such as Gemini 3.7 Flash (3.4$\times$ more efficient), Gemini 3.1 Pro (3.2$\times$), and GPT-5.6 Terra (2.7$\times$) undercut Sonnet 4.6 across all three resource dimensions. This disparity illustrates how high generation verbosity inflates the footprint of models that might otherwise appear competitive under per-token metrics.

\begin{figure}[t]
    \centering
    \begin{tikzpicture}
    \begin{axis}[cleer,
        scale only axis, width=0.53\columnwidth, height=9.4cm,
        xmode=log, log basis x=10, xmin=0.035, xmax=12, ymin=-0.6, ymax=20.6,
        xtick={0.1,0.25,0.5,1,2,4}, xticklabels={0.1,0.25,0.5,1,2,4},
        ytick={0,...,20}, yticklabels={{Claude Sonnet 5},{Claude Sonnet 4.6},{Gemini 3.5 Flash},{GPT-5.5},{Claude Sonnet 4.5},{GPT-5.4},{Claude Opus 4.8},{Gemini 3.6 Flash},{GPT-5.4 mini},{Gemini 3.1 Pro},{Claude Opus 4.7},{Gemini 3.7 Flash},{GPT-5.4 nano},{GPT-5.1},{Claude Fable 5},{Claude Haiku 4.5},{Claude Opus 5},{GPT-5.6 Terra},{Gemini 3.5 Flash-Lite},{GPT-5.6 Luna},{GPT-5.6 Sol}},
        yticklabel style={text=cleerink}, xticklabel style={font=\tiny},
        xmajorgrids,
        xlabel={Efficiency relative to best peer (log scale)},
        legend style={at={(0.35,1.01)}, anchor=south, legend columns=2, /tikz/every even column/.append style={column sep=6pt}},
        clip=false,
    ]
    \addlegendimage{only marks, mark=*, mark size=2pt, draw=cleerink, fill=cleerorange}
    \addlegendentry{More efficient than every peer}
    \addlegendimage{only marks, mark=*, mark size=2pt, draw=cleerink, fill=cleercool}
    \addlegendentry{A peer is more efficient}
    \addlegendimage{cleergrid, line width=4pt}
    \addlegendentry{Range over all weightings}
    \draw[cleerink, line width=0.7pt] (axis cs:1,-0.6) -- (axis cs:1,20.6);
    \begin{scope}[cleercool!40!white, line width=4pt]
    \draw (axis cs:0.043,0) -- (axis cs:0.115,0);
    \draw (axis cs:0.083,1) -- (axis cs:0.148,1);
    \draw (axis cs:0.072,2) -- (axis cs:0.532,2);
    \draw (axis cs:0.093,3) -- (axis cs:0.457,3);
    \draw (axis cs:0.172,4) -- (axis cs:0.3,4);
    \draw (axis cs:0.123,5) -- (axis cs:0.534,5);
    \draw (axis cs:0.183,6) -- (axis cs:0.308,6);
    \draw (axis cs:0.153,7) -- (axis cs:0.815,7);
    \draw (axis cs:0.2,8) -- (axis cs:0.531,8);
    \draw (axis cs:0.187,9) -- (axis cs:1.049,9);
    \draw (axis cs:0.294,10) -- (axis cs:0.467,10);
    \draw (axis cs:0.24,11) -- (axis cs:0.95,11);
    \draw (axis cs:0.16,12) -- (axis cs:0.79,12);
    \draw (axis cs:0.198,13) -- (axis cs:0.743,13);
    \draw (axis cs:0.671,14) -- (axis cs:1.031,14);
    \draw (axis cs:0.376,15) -- (axis cs:1.885,15);
    \end{scope}
    \begin{scope}[cleerorange!30!white, line width=4pt]
    \draw (axis cs:0.97,16) -- (axis cs:1.491,16);
    \draw (axis cs:1.465,17) -- (axis cs:1.756,17);
    \draw (axis cs:1.175,18) -- (axis cs:3.559,18);
    \draw (axis cs:1.053,19) -- (axis cs:4.16,19);
    \end{scope}
    \begin{scope}[every node/.style={font=\tiny\bfseries, text=cleerink, anchor=east, inner sep=0pt}]
    \node at (axis cs:12,0) {0.07$\times$};  \node at (axis cs:12,1) {0.12$\times$};
    \node at (axis cs:12,2) {0.18$\times$};  \node at (axis cs:12,3) {0.19$\times$};
    \node at (axis cs:12,4) {0.22$\times$};  \node at (axis cs:12,5) {0.23$\times$};
    \node at (axis cs:12,6) {0.24$\times$};  \node at (axis cs:12,7) {0.32$\times$};
    \node at (axis cs:12,8) {0.35$\times$};  \node at (axis cs:12,9) {0.38$\times$};
    \node at (axis cs:12,10) {0.39$\times$}; \node at (axis cs:12,11) {0.40$\times$};
    \node at (axis cs:12,12) {0.41$\times$}; \node at (axis cs:12,13) {0.44$\times$};
    \node at (axis cs:12,14) {0.79$\times$}; \node at (axis cs:12,15) {0.80$\times$};
    \node at (axis cs:12,16) {1.27$\times$}; \node at (axis cs:12,17) {1.56$\times$};
    \node at (axis cs:12,18) {2.03$\times$}; \node at (axis cs:12,19) {2.50$\times$};
    \node at (axis cs:12,20) {2.95$\times$};
    \end{scope}
    \addplot[only marks, mark=*, mark size=1.8pt, draw=cleerink, line width=0.3pt, fill=cleercool, forget plot] coordinates {(0.07,0) (0.12,1) (0.18,2) (0.19,3) (0.22,4) (0.23,5) (0.24,6) (0.32,7) (0.35,8) (0.38,9) (0.39,10) (0.4,11) (0.41,12) (0.44,13) (0.79,14) (0.8,15)};
    \addplot[only marks, mark=*, mark size=1.8pt, draw=cleerink, line width=0.3pt, fill=cleerorange, forget plot] coordinates {(1.27,16) (1.56,17) (2.03,18) (2.5,19) (2.95,20)};
    \end{axis}
    \end{tikzpicture}
    \caption{Efficiency of each model relative to its most efficient peer at the same or higher intelligence, combining time, cost, and energy. Dots show equal weights; bars show the range over all weightings (10--80\% per axis).}
    \label{fig:12}
\end{figure}
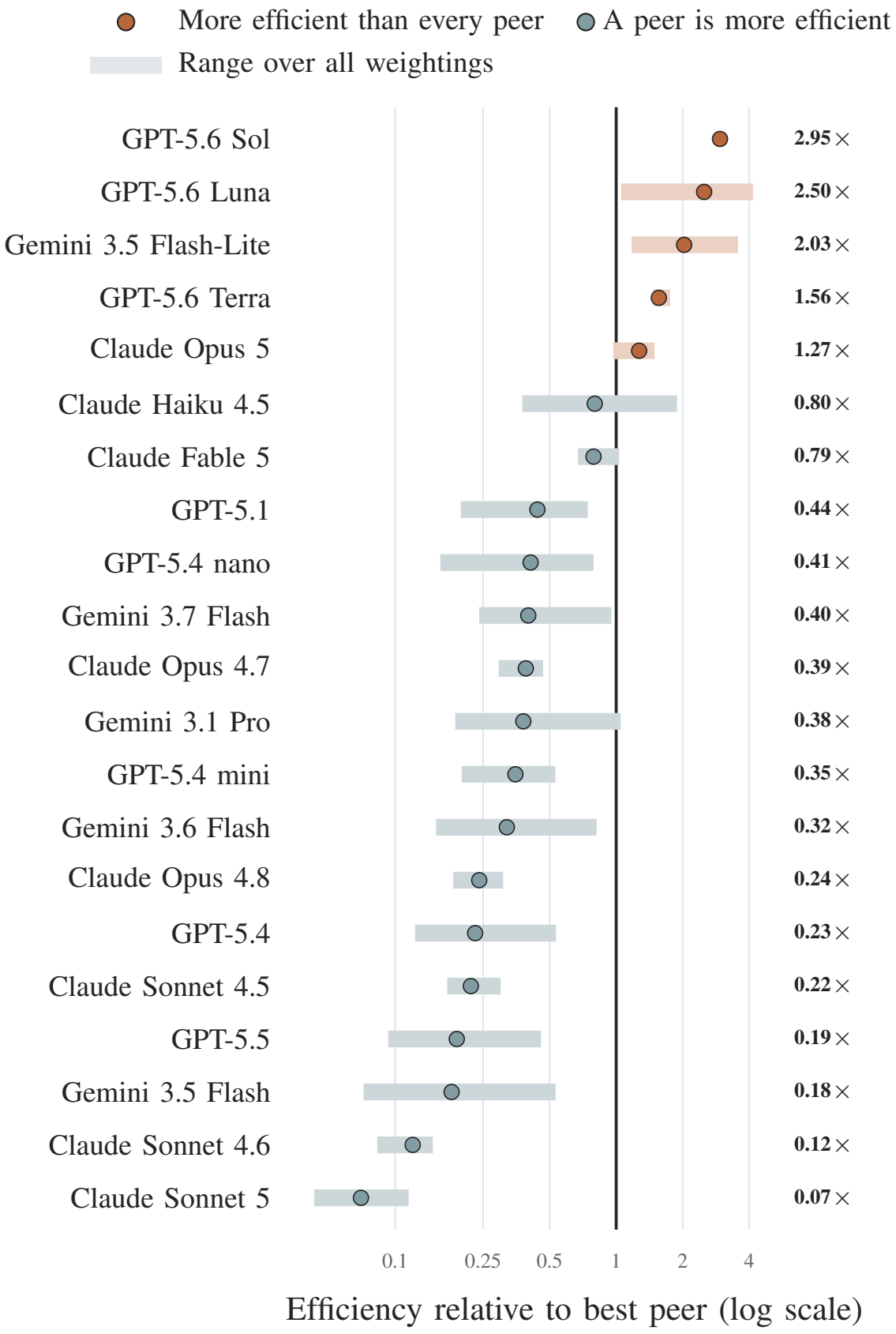

Looking across the broader benchmark in Figure~\ref{fig:12}, the most efficient models are not necessarily the largest frontier models, but rather \emph{the most efficient models at a given intelligence tier}. Within the high-capability tier, GPT-5.6 Sol is one of the most efficient models, operating 2.95$\times$ more efficiently across time, cost, and energy than its closest peer; as the leading frontier model, Claude Opus 5 similarly leads its capability bracket at 1.27$\times$ efficiency. Conversely, Claude Sonnet 5 represents one of the least efficient models evaluated (0.07$\times$ relative to its best peer) due to the excessive verbosity that drives its energy consumption and latency up to near-Opus levels while delivering lower levels of performance, allowing more efficient alternatives like GPT-5.6 Luna, which leads its intelligence bucket, to solve the same tasks at a fraction of the resource requirements. This indicates that using the most efficient model does not require identifying a single winner; it requires selecting the most resource-efficient model that clears the required competency threshold for the specific task at hand.

Ultimately, the energy footprint of an AI model is the product of its size and architecture, the hardware it runs on, the infrastructure and serving conditions under which it is deployed, and, in practice, how verbose its outputs are. CLEER captures these factors by grounding token-based estimates for closed models in empirical measurements of open-weight proxies operating under representative deployment conditions to better understand and quantify the environmental impact of this technology.

\vspace{-1EM}

\section{Conclusion and Future Directions}\label{sec_conclusion}

The field of AI is growing rapidly, and it is important for researchers, developers, and decision makers to be aware of the energy demands and environmental impacts of model deployment. Building upon extensive energy benchmarking of open-weight models and a series of statistical approximations, we have developed CLEER, an approach that is able to provide empirically informed energy efficiency estimates for the most popular closed AI models. Instead of predicting an exact number, we estimate a range, allowing different members of the ecosystem to choose the degree of precision and assumptions that best reflect the downstream usage that they will make of them. We are also working directly with AI model developers in order to gather more empirical data that will further inform and hone our approach, with the goal of eventually relying solely on empirically gathered data even for closed models. While there is currently no governance structure to incentivize this, in-progress legislation such as the European Union's AI Act~\cite{euaiact2026consolidated} may make these kinds of disclosures mandatory in the future, and having the necessary mechanisms in place will make this easier to implement.

To make these estimates accessible beyond this paper, we release them through a public \underline{CLEER dashboard\footnote{\url{https://cleerdash.sustainableaigroup.com/}}}, which reports per-prompt energy consumption and carbon emissions ranges for every closed and open-weight model in our study, under two different use cases (chat and agentic), as well as accounting for verbosity variations. The dashboard will be updated regularly, as new models are released and as additional measurements become available, so that its estimates stay current with model development.

Our hope is that the CLEER approach will provide actionable estimates that allow decision makers, policymakers, and individual users to make informed decisions regarding AI model sustainability. As such, we envision that CLEER can be applied in practice by taking its output ranges and converting them to full facility energy and carbon emissions by adding factors such as facility overhead and the carbon intensity of the energy sources used by data centers. We are currently developing a materiality assessment and system boundary methodology to make this possible. Our overarching goal is to move the state-of-the-art in AI energy estimates forward by leveraging the most extensive AI energy benchmarking carried out to date to allow the AI community to have a better understanding of its growing energy demands and environmental impacts.

\section{Author Biographies}

\noindent \textbf{Nidhal Jegham} is a Research Engineer at Sustainable AI Group, working on running the firm's empirical AI model testing program and developing statistically defensible methodologies that extend this work.  He is also a graduate student and teaching assistant in Statistics at the University of Rhode Island, working at the intersection of AI and sustainability. His research focuses on advancing transparent, data-driven insights that bridge technology, sustainability, and policy. \\

\noindent \textbf{Chan Young Koh} is a Research Engineer at Sustainable AI Group, where he carries out cutting-edge empirical testing and energy measurements of frontier AI models. He is a recent a University of Rhode Island Ph.D. graduate, where he worked on connecting computer vision, GeoAI, and robotics to improve pedestrian infrastructure accessibility, building systems for sidewalk assessment and robotic obstacle detection using computer vision and spatial sensing.  \\

\noindent \textbf{Boris Gamazaychikov} is the Co-founder and CEO of Sustainable Group.  He holds a degree in Environmental Engineering from the University of Maryland and brings over a decade of experience across engineering, consulting, and enterprise sustainability. Previously Head of AI Sustainability at Salesforce, he built the company’s AI sustainability strategy from the ground up. He brings over a decade of experience helping organizations translate complex environmental challenges into action. \\

\noindent \textbf{Sasha Luccioni} is the Co-founder and Chief Scientific Officer of Sustainable AI Group. She holds a PhD in AI from Université du Québec à Montréal and her work has helped define how the field understands and measures AI’s environmental footprint. Previously AI \& Climate Lead at Hugging Face, she combines foundational research, practical tools and benchmarks, and public engagement to connect AI research with climate action and make its environmental impacts measurable.

\clearpage
\onecolumn

\appendices

\section{List of Models tested and estimated}\label{list app}
\begin{table*}[h!]
\centering
\caption{List of open-weight models tested alongside their specifications. Models were run at FP8 on Hopper (H200) and 4-bit precision on Blackwell (B200, B300).}
\label{tab:open-models}
\small
\begin{tabular}{llrrcll}
\toprule
Model & Developer & Total Params & Active Params & Experts & GPUs & EP \\
\midrule
Kimi K3 & Moonshot & 2{,}800 & 104 & 16/896 & B200, B300 & 4, 8 \\
DeepSeek V4 Pro & DeepSeek & 1{,}600 & 49 & 6/384 & B200, B300 & 1, 2, 3, 6 \\
MiMo-V2.5-Pro & Xiaomi & 1{,}020 & 42 & 8/384 & B200, B300, H200 & 1, 2, 4, 8 \\
Kimi K2.6 & Moonshot & 1{,}000 & 32 & 8/384 & B200, B300, H200 & 1, 2, 4, 8 \\
GLM-5.2 & Zhipu & 744 & 40 & 8/256 & B200, B300 & 1, 2, 4, 8 \\
DeepSeek V3 & DeepSeek & 671 & 37 & 8/256 & H200 & 1, 2, 4 \\
MiniMax-M3 & MiniMax & 428 & 23 & 4/128 & B200, B300 & 1, 2, 4 \\
Qwen3.5 397B A17B & Alibaba & 397 & 17 & 10/512 & B200, B300 & 1, 2, 5 \\
GLM-4.7 & Zhipu & 355 & 32 & 8/160 & B200, B300, H200 & 1, 2, 4, 8 \\
DeepSeek V4 Flash & DeepSeek & 284 & 13 & 6/256 & B200, B300 & 1, 2, 3, 6 \\
Qwen3 235B A22B & Alibaba & 235 & 22 & 8/128 & H200 & 1, 2, 4 \\
GPT-OSS 120B & OpenAI & 120 & 5.1 & 4/128 & B200 & 1 \\
Qwen3 Next 80B A3B & Alibaba & 80 & 3 & 10/512 & B200, B300, H200 & 1, 2, 5 \\
Qwen3 30B A3B & Alibaba & 30 & 3 & 8/128 & H200 & 1, 2 \\
Gemma 4 26B A4B & Google & 25.2 & 3.8 & 8/128 & B200, B300, H200 & 1, 2, 4, 8 \\
GPT-OSS 20B & OpenAI & 20 & 3.6 & 4/32 & B200 & 1 \\
\bottomrule
\end{tabular}
\end{table*}

\begin{table*}[h!]
\centering
\caption{List of closed models estimated alongside their confidence score, serving hardware, proxies, and their corresponding weights.}
\label{tab:closed-models}
\resizebox{\textwidth}{!}{%
\begin{tabular}{lcclllll}
\toprule
Model & Serving & Confidence & Proxy 1 & Proxy 2 & Proxy 3 & Proxy 4 & Proxy 5 \\
\midrule
Claude Fable 5    & GPU & 0.13 & Kimi K3 (0.64) & DeepSeek V4 Pro (0.14) & Kimi K2.6 (0.10) & DeepSeek V3 0324 (0.07) & MiMo-V2.5-Pro (0.06) \\
Claude Opus 5     & GPU & 0.47 & Kimi K3 (0.57) & DeepSeek V4 Pro (0.19) & Kimi K2.6 (0.12) & DeepSeek V3 0324 (0.07) & MiMo-V2.5-Pro (0.06) \\
Claude Opus 4.8   & GPU & 0.60 & DeepSeek V4 Pro (0.77) & Kimi K3 (0.11) & Kimi K2.6 (0.08) & DeepSeek V3 0324 (0.02) & MiMo-V2.5-Pro (0.02) \\
Claude Opus 4.7   & GPU & 0.73 & DeepSeek V4 Pro (0.51) & Kimi K2.6 (0.24) & Kimi K3 (0.15) & DeepSeek V3 0324 (0.05) & MiMo-V2.5-Pro (0.05) \\
Claude Opus 4.6   & GPU & 0.73 & DeepSeek V4 Pro (0.51) & Kimi K2.6 (0.24) & Kimi K3 (0.15) & DeepSeek V3 0324 (0.05) & MiMo-V2.5-Pro (0.05) \\
Claude Opus 4.5   & GPU & 0.73 & DeepSeek V4 Pro (0.51) & Kimi K2.6 (0.25) & Kimi K3 (0.15) & DeepSeek V3 0324 (0.05) & MiMo-V2.5-Pro (0.05) \\
Claude Opus 4.1   & GPU & 0.73 & DeepSeek V4 Pro (0.51) & Kimi K2.6 (0.25) & Kimi K3 (0.15) & DeepSeek V3 0324 (0.05) & MiMo-V2.5-Pro (0.05) \\
Claude Opus 4     & GPU & 0.73 & DeepSeek V4 Pro (0.51) & Kimi K2.6 (0.25) & Kimi K3 (0.15) & DeepSeek V3 0324 (0.05) & MiMo-V2.5-Pro (0.05) \\
Claude Opus 3     & GPU & 0.25 & Kimi K2.6 (0.58) & DeepSeek V3 0324 (0.13) & MiMo-V2.5-Pro (0.11) & GLM-4.7 (0.10) & Qwen3 235B (0.09) \\
Claude Sonnet 5   & GPU & 0.75 & DeepSeek V4 Flash (0.59) & Kimi K2.6 (0.19) & DeepSeek V4 Pro (0.08) & DeepSeek V3 0324 (0.08) & Qwen3.5 397B A17B (0.06) \\
Claude Sonnet 4.6 & GPU & 0.75 & DeepSeek V4 Flash (0.61) & Kimi K2.6 (0.13) & DeepSeek V3 0324 (0.10) & Qwen3.5 397B A17B (0.08) & MiMo-V2.5-Pro (0.08) \\
Claude Sonnet 4.5 & GPU & 0.92 & GLM-4.7 (0.34) & Qwen3 235B (0.33) & Qwen3.5 397B A17B (0.11) & GLM-5.2 (0.11) & MiMo-V2.5-Pro (0.11) \\
Claude Sonnet 4   & GPU & 0.90 & GLM-5.2 (0.37) & Qwen3 235B (0.34) & GLM-4.7 (0.13) & GPT-OSS-120B (0.09) & MiniMax-M3 (0.08) \\
Claude Haiku 4.5  & GPU & 0.68 & Qwen3 30B (0.32) & GPT-OSS-20B (0.32) & Qwen3 Next 80B A3B (0.14) & Gemma 4 26B A4B (0.14) & GPT-OSS-120B (0.09) \\
Claude Haiku 3.5  & GPU & 0.40 & Qwen3 30B (0.42) & Gemma 4 26B A4B (0.21) & Qwen3 Next 80B A3B (0.21) & Qwen3 235B (0.09) & GLM-4.7 (0.08) \\
\midrule
GPT-5.6 Sol       & GPU & 0.47 & Kimi K3 (0.57) & DeepSeek V4 Pro (0.19) & Kimi K2.6 (0.12) & DeepSeek V3 0324 (0.07) & MiMo-V2.5-Pro (0.06) \\
GPT-5.6 Terra     & GPU & 0.75 & Kimi K2.6 (0.59) & DeepSeek V4 Pro (0.17) & DeepSeek V4 Flash (0.12) & Kimi K3 (0.08) & DeepSeek V3 0324 (0.05) \\
GPT-5.6 Luna      & GPU & 0.18 & DeepSeek V4 Flash (0.80) & GLM-4.7 (0.07) & Qwen3 235B (0.06) & GPT-OSS-120B (0.04) & Qwen3 Next 80B A3B (0.04) \\
GPT-5.5           & GPU & 0.47 & Kimi K3 (0.57) & DeepSeek V4 Pro (0.19) & Kimi K2.6 (0.12) & DeepSeek V3 0324 (0.07) & MiMo-V2.5-Pro (0.06) \\
GPT-5.4           & GPU & 0.67 & DeepSeek V4 Pro (0.77) & Kimi K2.6 (0.09) & Kimi K3 (0.09) & DeepSeek V3 0324 (0.03) & MiMo-V2.5-Pro (0.02) \\
GPT-5.3           & GPU & 0.67 & DeepSeek V4 Pro (0.77) & Kimi K2.6 (0.09) & Kimi K3 (0.09) & DeepSeek V3 0324 (0.03) & MiMo-V2.5-Pro (0.02) \\
GPT-5.2           & GPU & 0.67 & DeepSeek V4 Pro (0.77) & Kimi K2.6 (0.09) & Kimi K3 (0.09) & DeepSeek V3 0324 (0.03) & MiMo-V2.5-Pro (0.02) \\
GPT-5.1           & GPU & 0.67 & DeepSeek V4 Pro (0.77) & Kimi K2.6 (0.09) & Kimi K3 (0.09) & DeepSeek V3 0324 (0.03) & MiMo-V2.5-Pro (0.02) \\
GPT-5             & GPU & 0.67 & DeepSeek V4 Pro (0.77) & Kimi K2.6 (0.09) & Kimi K3 (0.09) & DeepSeek V3 0324 (0.03) & MiMo-V2.5-Pro (0.02) \\
GPT-4.1           & GPU & 0.60 & GLM-5.2 (0.34) & MiMo-V2.5-Pro (0.34) & DeepSeek V3 0324 (0.21) & Kimi K2.6 (0.06) & DeepSeek V4 Pro (0.05) \\
GPT-4o            & GPU & 0.71 & Qwen3 235B (0.31) & GLM-4.7 (0.19) & Qwen3 Next 80B A3B (0.18) & Gemma 4 26B A4B (0.18) & MiMo-V2.5-Pro (0.13) \\
GPT-5.4 mini      & GPU & 0.39 & DeepSeek V4 Flash (0.39) & GLM-4.7 (0.23) & Qwen3 235B (0.18) & GPT-OSS-120B (0.11) & Qwen3 Next 80B A3B (0.09) \\
GPT-5 mini        & GPU & 0.68 & GPT-OSS-120B (0.52) & Qwen3 Next 80B A3B (0.13) & Qwen3 235B (0.13) & Gemma 4 26B A4B (0.13) & GLM-4.7 (0.09) \\
GPT-4.1 mini      & GPU & 0.89 & Qwen3 Next 80B A3B (0.34) & Gemma 4 26B A4B (0.33) & GPT-OSS-120B (0.17) & Qwen3 30B (0.09) & GPT-OSS-20B (0.09) \\
GPT-5.4 nano      & GPU & 0.68 & GPT-OSS-120B (0.88) & Qwen3 Next 80B A3B (0.04) & Gemma 4 26B A4B (0.04) & Qwen3 235B (0.02) & Qwen3 30B (0.02) \\
GPT-5 nano        & GPU & 0.64 & Qwen3 30B (0.30) & GPT-OSS-20B (0.30) & Gemma 4 26B A4B (0.15) & Qwen3 Next 80B A3B (0.15) & GPT-OSS-120B (0.10) \\
GPT-4.1 nano      & GPU & 0.68 & Qwen3 30B (0.33) & GPT-OSS-20B (0.32) & Gemma 4 26B A4B (0.13) & Qwen3 Next 80B A3B (0.13) & GPT-OSS-120B (0.08) \\
\midrule
Gemini 3.1 Pro        & TPU & -- & \multicolumn{5}{c}{--} \\
Gemini 3 Pro          & TPU & -- & \multicolumn{5}{c}{--} \\
Gemini 2.5 Pro        & TPU & -- & \multicolumn{5}{c}{--} \\
Gemini 3.7 Flash      & TPU & -- & \multicolumn{5}{c}{--} \\
Gemini 3.6 Flash      & TPU & -- & \multicolumn{5}{c}{--} \\
Gemini 3.5 Flash      & TPU & -- & \multicolumn{5}{c}{--} \\
Gemini 2.0 Flash      & TPU & -- & \multicolumn{5}{c}{--} \\
Gemini 3.5 Flash-Lite & TPU & -- & \multicolumn{5}{c}{--} \\
\bottomrule
\end{tabular}%
}
\end{table*}

\begin{table*}[h!]
\centering
\caption{Inference serving configuration by accelerator family.}
\label{tab:serving-config}
\small
\renewcommand{\arraystretch}{1.25}
\begin{tabular}{>{\raggedright\arraybackslash}p{2.6cm}
                >{\raggedright\arraybackslash}p{2.6cm}
                >{\raggedright\arraybackslash}p{2.6cm}}
\toprule
\textbf{Setting} & \textbf{Hopper (H200)} & \textbf{Blackwell (B200, B300)} \\
\midrule
TDP per GPU & 700\,W & 1{,}000\,W (B200), 1{,}100\,W (B300) \\
vLLM version & 0.24 & 0.26 \\
Weight precision & FP8 & FP4 \\
KV-cache precision & BF16 & FP8 \\
Attention backend & FlashAttention, FlashInfer & FlashAttention, FlashInfer \\
MoE backend & CUTLASS, DeepGEMM, Triton, Marlin & FlashInfer TensorRT-LLM, Triton, Marlin \\
Expert all-to-all & All-gather / reduce-scatter & FlashInfer NVLink, all-gather / reduce-scatter \\
\bottomrule
\end{tabular}
\end{table*}

\begin{table*}[h!]
\caption{Data provenance across the CLEER pipeline, indicating whether each stage's inputs and outputs are measured, estimated, or inferred.}

\begin{tabular}{cccc}
Stage  & Quantity &  Input Category & Output Category\\
\midrule\noalign{}
Empirical benchmarking & TPS, Batch Size, Power Draw & Measured &
Measured \\
DeepSeek deployment validation & DeepSeek reported Values & Measured &
Measured \\
Active vs total parameters & Total/active parameter counts for the
 open models & Measured & Measured \\
Active vs total parameters & Correlation of benchmark variables with
parameter counts & Measured & Measured \\
Clustering & Closed model's estimated active/total parameters (stage 1
kNN) & Measured & Estimated \\
Clustering & Feature weights for stage 2 matching & Measured/Estimated &
Estimated \\
Clustering & Five nearest donors and their per-donor weights & Estimated
& Estimated \\
Clustering & Distance/confidence score & Estimated & Inferred \\
Projecting TPS of Closed Models & five percentile TPS/TTFT anchors
for the closed model & Measured & Measured \\
Projecting TPS of Closed Models & Implied batch size at a target
percentile & Measured & Inferred \\
Projecting TPS of Closed Models & Power draw at that batch size &
Measured & Inferred \\
Projecting TPS of Closed Models & Power per request & Inferred &
Inferred \\
Projecting TPS of Closed Models & Combined power per percentile across
matched configs & Inferred/Estimated & Estimated \\
Energy Per Token & Energy per input and output token &
Estimated & Estimated \\
\end{tabular}
\label{tab:provenance}

\end{table*}

\clearpage

\section{TPU Testing Approach}\label{appendix-a}

Google's Gemini models require a dedicated estimation pipeline due to the fact that Google serves Gemini exclusively on TPUs, where neither an open-weight proxy pool nor public hardware power sweeps exist. Rather than clustering Gemini against GPU-based open-weight models, we anchor our estimates directly to Google's empirical disclosure, which reports a median query footprint of roughly 0.14 Wh in accelerator energy~\cite{elsworth2025measuringenvironmentalimpactdelivering} and resolve the remaining deployment parameters through a constrained Monte Carlo simulation built on published Artificial Analysis latency data.

We calibrate this framework by reverse-engineering the unobserved operational batch size of Gemini 2.0 Flash. Google's disclosure methodology calculates energy per prompt per model, ranks those models, and reports the mean of whichever single model serves the 50th-percentile prompt; as the default engine for Gemini Apps during the disclosure period, 2.0 Flash carried the vast majority of prompt traffic and represents the clear median anchor. Assuming a standard non-reasoning query (300 input and 1,000 output tokens), we bound hardware utilization to 30\%--60\% based on published mean-power-to-TDP ratios across TPU generations (42\% on v4i, 33\% on v5e, and 51\% on v6e)~\cite{jouppi2021ten, gul2026energy, tpuVgpu2026, schneider2025lifecycleemissionsaihardware}. Holding chip allocation to 4--16 Trillium (v6e) chips at 300W TDP~\cite{sharma2025aiacceleratorslargelanguage} and locking in published throughput, solving for the batch size required to reproduce Google's 0.14 Wh figure yields an empirical baseline of 4 to 32 concurrent requests.

To reflect actual serving conditions, we couple these parameters using a Gaussian copula rather than treating variables independently. In production, concurrency dictates performance, where higher batch sizes drive up hardware utilization and lengthen TTFT, while decreasing per-stream TPS. We formalize these relationships by drawing correlation strengths dynamically within a 40\%--60\% range on each iteration. Hardware pools are assigned chronologically and by capability tier: models released before November 2025 are assigned exclusively to Trillium (v6e), whereas later releases sample from a v6e and Ironwood (600W TDP) mix to reflect Ironwood's general availability~\cite{sharma2025aiacceleratorslargelanguage}. Cluster sizes scale with the number of parameters, with 2 to 8 chips for Flash-Lite, 4 to 16 for Flash, and 8 to 16 for Pro. We note that these ranges reflect active parameter deployment, not the full model.

Finally, we extend this baseline to Ironwood generation TPUs by anchoring to memory bandwidth improvements as a proxy. Because Google's disclosure predates Ironwood, no official production numbers exist for TPU v7. However, autoregressive decoding is memory-bandwidth-bound since each step streams weights and KV-caches out of HBM, meaning memory bandwidth dictates how many concurrent sequences a chip can sustain before per-token latency collapses. While Ironwood offers 2.5$\times$ the peak compute and 6$\times$ the HBM capacity of v6e, its 4.5$\times$ increase in HBM bandwidth represents the true physical scaling limit for serving concurrency~\cite{tpu6e, tpu7}. We therefore scale the calibrated v6e batch range proportionally by 4.5$\times$, yielding a deployment range of 18 to 144 concurrent requests for Ironwood-hosted models.

\end{document}